\documentclass[a4paper]{cas-sc}
\ExplSyntaxOn
\cs_set:Npn \__first_footerline: {\group_begin: \small \sffamily \__short_authors: \group_end:}
\ExplSyntaxOff

\usepackage[authoryear]{natbib}

\usepackage{subcaption}   
\usepackage{dsfont}
\newcommand{\ind}{\mathds{1}}
\usepackage{float}

\def\tsc#1{\csdef{#1}{\textsc{\lowercase{#1}}\xspace}}
\tsc{WGM}
\tsc{QE}

\begin{document}

\let\WriteBookmarks\relax
\def\floatpagepagefraction{1}
\def\textpagefraction{.001}

\shorttitle{Label-free performance estimation under distribution shift}    

\shortauthors{T. Flühmann et al.}  

\title [mode = title]{Towards reliable label-free performance estimation under distribution shift}

\author[1,2,3,4]{Tim Flühmann}[orcid=0009-0005-0382-4675]

\cormark[1]

\ead{tim.fluehmann@unibe.ch}

\credit{Writing – original draft, Conceptualization, Formal analysis, Validation, Visualization, Methodology, Software}

\affiliation[1]{organization={Department of Digital Medicine, University of Bern},
            addressline={Murtenstrasse 31}, 
            city={Bern},
            postcode={3008}, 
            country={Switzerland}}
\affiliation[2]{organization={Department of Diabetes, Endocrinology, Nutritional Medicine and Metabolism, Bern University Hospital},
            addressline={Freiburgstrasse 15}, 
            city={Bern},
            postcode={3010}, 
            country={Switzerland}}
\affiliation[3]{organization={Diabetes Center Berne},
            addressline={Freiburgstrasse 3}, 
            city={Bern},
            postcode={3010}, 
            country={Switzerland}}
\affiliation[4]{organization={Graduate School for Cellular and Biomedical Sciences, University of Bern},
            addressline={Mittelstrasse 43}, 
            city={Bern},
            postcode={3012}, 
            country={Switzerland}}
\cortext[1]{Corresponding author}
            
\author[1,2,3]{Alceu Bissoto}[orcid=0000-0003-2293-6160]

\credit{Conceptualization, Writing – review \& editing}

\author[1,2,3,4]{Trung-Dung Hoang}[orcid=0009-0005-4743-3246]

\credit{Conceptualization, Writing – review \& editing}

\author[1,2,3]{Lisa M. Koch}[orcid=0000-0003-4377-7074]

\ead{lisa.koch@unibe.ch}

\credit{Supervision, Conceptualization, Writing – review \& editing}

\begin{abstract}
Monitoring the performance of medical image classifiers after deployment is essential for their safe use, but ground-truth labels are rarely available at the required scale. Confidence-based performance estimators address this problem using only the outputs of the deployed model. However, most of them estimate accuracy alone, several are restricted to binary classification, and all of them rely on a relationship between confidence and correctness which may break under distribution shifts. This work presents a framework for label-free estimation of clinically relevant performance metrics under distribution shift that addresses all three limitations above. We extend two confidence-based estimators to the multi-class confusion matrix, which enables label-free estimation of clinically relevant metrics such as precision and recall. We further introduce post-hoc calibration methods tailored to confusion-matrix estimation, which match the calibrated probabilities to the distribution of true labels within each predicted class. We evaluated the estimators under prevalence and acquisition shifts in binary chest-radiograph classification and three-class diabetic-retinopathy grading. Under both shifts, all estimators were systematically biased regardless of the calibration method, and accurate aggregate estimates could conceal large class-specific errors. Shift-aware mitigation, namely prior correction under prevalence shift and subgroup-specific calibration under acquisition shift, recovered accurate estimates of both aggregate and class-specific metrics across the evaluated shifts when combined with the proposed calibrators, whereas substantial errors remained with standard calibration.
While requiring additional information at deployment time, these shift-aware strategies are necessary to achieve reliable label-free estimates of clinically relevant metrics under distribution shift\footnote{Code available at \url{https://github.com/mlm-lab-research/towards_reliable_performance_estimation}}.
\end{abstract}


\maketitle

\section{Introduction}
Deep learning models in medical imaging can perform excellently during development~\citep{liuComparisonDeepLearning2019}, yet can fail silently after deployment when the target domain differs from the training data. 
For example, after a classifier is integrated into a routine clinical workflow, a scanner may be replaced, an acquisition protocol updated, referral patterns may change, or the demographics of the screened population may drift, leading to potential model performance degradation. 

Ensuring the safe use of machine learning models in clinical decision-making therefore requires reliable monitoring of post-deployment performance.
This is not just a practical, but also a regulatory concern. Recent regulation makes the need to monitor AI-enabled systems more explicit: providers of high-risk AI systems are required to operate post-market monitoring systems that actively collect and analyse data on performance throughout the system's lifetime \citep{MDR2017,AIAct2024}, and change-control frameworks for AI-enabled device software presuppose that performance can be tracked after deployment \citep{FDA_PCCP2024}.

Ideally, model outputs are compared against ground-truth annotations, but acquiring labels in domains such as medical imaging is often expensive, delayed, or infeasible at the scale required for continuous monitoring. This has motivated a growing body of work on label-free performance estimation \citep{baek2022agreement, Chen2021Detecting, Deng2021Are, Deng2021What, garg2021leveraging, guillory2021predicting, Khramtsova2025Source-Free, KhramtsovaLeveraging, kivimaki2025confidence, kivimaki2025performance, Liu2025ALSA:, li2022estimating, Miller2021Accuracy, Platanios2016Estimating, Roschewitz2023Distance, Xie2024MaNo:, Xie2024Leveraging, Xie2023On, białek2024estimatingmodelperformancecovariate, Fluehmann_Bissoto_Hoang_Koch_2026, Volpi2025LEAP:, Volpi2025QuAcc:, Chen2021Mandoline:, El-Hay2022Estimating, El-Hay2025Extensive, Chen2023Scoring}, which aims to estimate model performance on unlabelled target data using only quantities available at deployment time. Confidence-based predictors are particularly attractive for post-market surveillance as they require only the outputs of the deployed classifier and are free of additional labelling requirements.

However, current confidence-based approaches remain limited in three important ways. First, most existing methods predict accuracy. In medical imaging, accuracy alone is often an insufficient summary of model performance~\citep{maier-heinMetricsReloadedRecommendations2024}. Clinical deployment decisions may depend on sensitivity, specificity, balanced accuracy, or class-specific error rates. These metrics are especially important under class imbalance, where high accuracy can be achieved despite poor performance on clinically relevant minority classes. Therefore, reliable model monitoring in medical imaging requires estimating not only accuracy, but the full confusion matrix from which clinically relevant metrics are derived. Second, a group of estimators is formulated for binary classification~\citep{kivimaki2025performance, kivimaki2025confidence, Fluehmann_Bissoto_Hoang_Koch_2026}, whereas many clinically relevant medical imaging tasks are naturally multi-class problems. In the multi-class setting, estimating whether a prediction is correct is not sufficient: one must also estimate how errors are distributed across the remaining classes. Third, confidence-based estimators rely on a stable relationship between model scores and correctness (i.e., model calibration) between training and deployment. Distribution shifts can disrupt this relationship by degrading calibration \citep{Roschewitz2025Where}, for example, through changes in class prevalence or by altering the score distributions associated with specific acquisition conditions. Existing evaluations typically aggregate performance across multiple, uncontrolled shift types, making it difficult to isolate when and why individual methods succeed or fail. Consequently, it remains unclear when label-free performance estimation remains reliable under clinically relevant shifts, and which interventions can recover useful estimates.

\begin{figure*}[pos=t]
    \centering
    \includegraphics[width=0.98\linewidth]{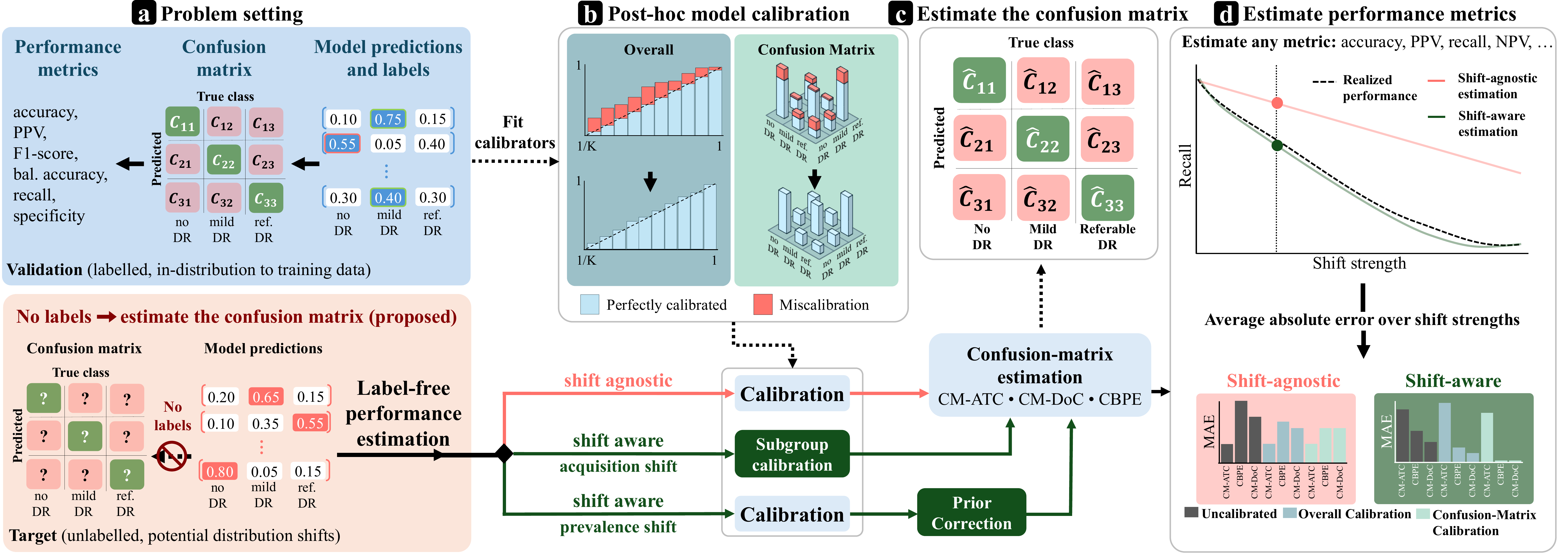}
    \caption{Label-free performance monitoring in a clinical setting. \textbf{a.} On labelled validation data, model predictions and labels give the confusion matrix, from which any clinically relevant performance metric follows. On unlabelled target data, which may be affected by distribution shifts, the confusion matrix is unknown and must be estimated from the model's predictions alone. \textbf{b.} Calibrators are fitted on the validation data. In addition to established overall calibration, we introduce confusion-matrix calibration, which is tailored to the downstream task of label-free performance estimation. \textbf{c.} We extend two confidence-based accuracy estimators, average thresholded confidence (ATC) and difference of confidences (DoC), as well as the binary confusion-matrix estimator CBPE, to the full multi-class confusion matrix. Besides the correct predictions, the estimators must capture how errors are distributed across the remaining classes. Depending on the expected shift, estimation follows a shift-agnostic workflow or one of two shift-aware workflows: for acquisition shift, subgroup calibration replaces overall calibration; for prevalence shift, a prior correction is applied on top of calibration. \textbf{d.} Performance metrics are derived from the estimated confusion matrix and evaluated by their mean absolute error with respect to the realized performance across shift strengths.}
    \label{fig:overview}
\end{figure*}

In this work, we address the first two limitations by developing a label-free framework generalized to the multi-class setting for estimating clinically relevant performance metrics through the confusion matrix (Fig.~\ref{fig:overview}). Additionally, we show how shifts can systematically degrade confidence-based estimators and that common calibration techniques leave these estimators just as vulnerable. Instead, we introduce calibration techniques tailored to confusion matrix estimation and show that, when coupled with shift-specific strategies, these calibrations can recover accurate performance estimates.

Our contributions are threefold:
\begin{enumerate}
    \item Building on our previous work~\citep{Fluehmann_Bissoto_Hoang_Koch_2026}, in which we generalized two confidence-based accuracy estimators to estimate the full confusion matrix, we now extend this framework to the multi-class setting. This enables label-free estimation of clinically relevant performance metrics beyond accuracy in multi-class classification. 
    
    \item We evaluate the resulting estimators under prevalence and acquisition shifts, pair them with state-of-the-art calibration methods, and introduce novel calibration techniques tailored to label-free confusion-matrix estimation.
    
    \item We analyse the failure modes of these estimators under distribution shift and show that shift-aware mitigation can recover near-perfect performance estimates when the underlying shift assumptions are satisfied.
\end{enumerate}

\paragraph{Relation to the preliminary version of this article.} This article extends our previous work~\citep{Fluehmann_Bissoto_Hoang_Koch_2026}, in which we generalized two established confidence-based accuracy estimators to the binary confusion matrix. The present work adds: (i) a generalization of all estimators to multi-class classification, together with the corresponding multi-class experiments on diabetic retinopathy grading; (ii) calibration methods tailored to confusion-matrix estimation, including bias-augmented class-specific temperature scaling and confusion-matrix temperature scaling; (iii) the shift-aware estimation framework and its evaluation under both prevalence and acquisition shift; (iv) an analysis of calibration behaviour across the shift range; and (v) an evaluation of prevalence correction with target priors estimated from the unlabelled deployment data by expectation maximization.

\section{Related work} %
\subsection{Unsupervised performance prediction}

In order to monitor model performance on an unlabelled, potentially out-of-distribution target dataset, multiple label-free performance estimation methods have been proposed. These methods can be distinguished along three main axes: the target metric they estimate, the signal they leverage, and the shift model they implicitly or explicitly assume. The literature is dominated by methods that estimate accuracy or error on the target domain \citep{baek2022agreement,Chen2021Detecting,Deng2021Are,Deng2021What,garg2021leveraging,guillory2021predicting,Khramtsova2025Source-Free,KhramtsovaLeveraging,kivimaki2025confidence,Liu2025ALSA:,li2022estimating,Miller2021Accuracy,Platanios2016Estimating,Roschewitz2023Distance,Xie2024MaNo:,Xie2024Leveraging,Xie2023On}. While this can be useful for detecting general performance degradation, scalar accuracy is often insufficient in clinical settings: class imbalance in the training data can mask poor performance on minority classes, and shifts in disease prevalence at deployment further change the interpretation of aggregate metrics. Consequently, a smaller but particularly relevant line of work aims to estimate class-wise or confusion-matrix-derived quantities, including class-wise accuracy, precision, recall, $\mathrm{F}$1-score, and other clinically relevant metrics \citep{białek2024estimatingmodelperformancecovariate,kivimaki2025performance,Fluehmann_Bissoto_Hoang_Koch_2026,Volpi2025LEAP:,Volpi2025QuAcc:,Chen2021Mandoline:,El-Hay2025Extensive}.

With respect to the signal used for label-free estimation, existing methods can be grouped into a few broad families. Confidence-based methods use the model’s predicted confidence scores as a proxy for correctness, either by summarizing the score distribution on the target data directly, or by comparing it against a reference established on labelled source data \citep{kivimaki2025confidence, garg2021leveraging, guillory2021predicting}. A comparatively small line of work extends confidence-based performance estimation beyond accuracy, enabling estimation of confusion-matrix-derived quantities and other clinically relevant metrics \citep{białek2024estimatingmodelperformancecovariate, kivimaki2025performance, Fluehmann_Bissoto_Hoang_Koch_2026}.
Agreement-based methods instead use consistency between multiple classifiers or ensembles as the main signal, assuming that agreement or disagreement on unlabelled target data is informative about target performance \citep{baek2022agreement,Chen2021Detecting,Platanios2016Estimating}. A third family uses distributional or representation-based signals, such as distances to the training distribution or other internal model representations, to infer whether the target data are likely to induce degraded performance \citep{Roschewitz2023Distance, Khramtsova2025Source-Free, KhramtsovaLeveraging, Liu2025ALSA:, Xie2024MaNo:, Xie2024Leveraging, Xie2023On}. Finally, proxy-task and dataset-level approaches estimate performance from auxiliary signals that can be measured without task labels \citep{Deng2021Are, Chen2023Scoring}.

These methods also differ in how explicitly they address specific distribution shifts. One important distinction is between prevalence shift and covariate or acquisition shift. Under prevalence shift, the class distribution changes between source and target data, while the class-conditional data-generating process is assumed to remain stable. This setting is particularly relevant for metrics such as precision, accuracy, and $\mathrm{F}1$-score, which can change substantially when disease prevalence changes \citep{Volpi2025QuAcc:,Volpi2025LEAP:}. In contrast, covariate, acquisition, or broader in-the-wild shifts affect the input distribution itself. In medical imaging, such shifts may arise from differences in scanners, acquisition protocols, patient populations, or clinical sites. Many confidence-, agreement-, and representation-based methods are primarily evaluated in this setting~\citep{Roschewitz2023Distance,Khramtsova2025Source-Free,białek2024estimatingmodelperformancecovariate, Chen2021Mandoline:, El-Hay2022Estimating, El-Hay2025Extensive}.

\subsection{Model calibration}
Calibration describes the agreement between a model’s predicted probabilities and the empirical frequency of correctness. A classifier is calibrated if, among all samples assigned a confidence of $s$, approximately a fraction $s$ is correctly classified.
A common way to improve calibration is post-hoc calibration, where the trained model is kept fixed and only its output probabilities are adjusted using a labelled validation set. Temperature scaling~\citep{Guo2017On} rescales the logits by a single learned temperature before applying the softmax and has become a standard baseline for neural network calibration. Isotonic regression~\citep{zadrozny2002transforming} instead learns a non-parametric monotonic mapping from uncalibrated scores to calibrated probabilities, making it more flexible but can be more prone to overfitting on small calibration sets. In imbalanced settings, global calibration can be insufficient because confidence may behave differently across classes. Class-specific temperature scaling~\citep{li2022estimating} therefore learns separate calibration parameters per class and can improve class-wise calibration, which is particularly relevant for imbalanced medical datasets.

Calibration can also be improved during training. Instead of correcting probabilities after training, in-training methods modify the learning objective or training procedure to encourage better calibrated predictions. Examples include label smoothing, entropy regularization, uncertainty-aware losses, Bayesian methods, ensembles, and other regularization strategies that reduce overconfident predictions \citep{Wang2024Calibration,Roschewitz2025Where}. 

Under dataset shift, calibration learned on a source or validation distribution may no longer hold on the target distribution. Under acquisition shift, target samples may differ from the training distribution, causing the relationship between confidence and correctness to change \citep{Roschewitz2025Where}. Under prevalence or label shift, the class priors change, which can also make probabilities miscalibrated on the target population even if class-conditional distributions remain stable \citep{Godau2025Navigating}. This is important for label-free performance estimation, because many methods use confidence scores as a proxy for correctness. If calibration degrades under shift, confidence-based estimates of accuracy or clinically relevant metrics can become biased.

\section{Background}
\subsection{Problem setting}
We consider a \(K\)-class classification problem with input space \(\mathcal{X}\) and label space
\(\mathcal{Y}=\{1,\dots,K\}\).
Let \(p\) denote the development distribution, from which the training and validation data are drawn, and \(q\) the target distribution encountered at deployment.
A classifier is trained on a labelled training dataset
$
    D_{\mathrm{train}}=\{(x_n,y_n)\}_{n=1}^{N_{\mathrm{train}}}\sim p,
$
and evaluated on a labelled validation dataset \(D_{\mathrm{val}}\sim p\), which is
in-distribution with respect to the training data. At deployment, the classifier is applied to an unlabelled target dataset $D_{\mathrm{test}}=\{x_n\}_{n=1}^{N_{\mathrm{test}}}\sim q,$ where the corresponding labels are generally unavailable and where \(q\) may differ from \(p\) due to dataset shift.
For an input \(x\in\mathcal{X}\), a classifier \(f:\mathcal{X}\to\mathbb{R}^K\) produces a vector of class scores $\mathbf{z}(x)=[z_1(x),\dots,z_K(x)],$ commonly referred to as \textit{logits}. These logits are transformed into class probabilities using the softmax function, 
\begin{equation*}
    p_k(x)=\frac{\exp(z_k(x))}
    {\sum_{j=1}^{K}\exp(z_j(x))},
    \qquad k=1,\dots,K.
\end{equation*}
We denote the resulting probability vector by \(\mathbf{p}(x)=[p_1(x),\dots,p_K(x)]\). The predicted class is $\hat{y}(x)=\arg\max_k p_k(x),$ and the associated confidence score is defined as $s(x)=\max_k p_k(x).$

The objective is to estimate predictive performance on \(D_{\mathrm{test}}\) without access to the
target labels. We assume access to the model outputs on \(D_{\mathrm{val}}\) and \(D_{\mathrm{test}}\),
including predicted probabilities and logits. Depending on the
estimator, the target quantity may be a scalar metric, such as overall accuracy, or a more detailed
object, such as the full confusion matrix \(C\in\mathbb{N}^{K\times K}\) (see Table \ref{tab:conf_mat}), from which class-wise and clinically relevant performance
metrics can be derived.
In this work, we use the convention
that \(C_{ij}\) denotes the number of samples predicted as class \(i\) while belonging to true class
\(j\). Thus, rows correspond to predicted classes and columns correspond to true classes.

\begin{table}[pos=t]
\centering
\caption{Multi-class confusion matrix. Rows correspond to predicted classes and columns to true classes. The entry \(C_{ij}\) denotes samples predicted as class \(i\) but belonging to class \(j\).}\label{tab:conf_mat}
\begin{tabular}{c|cccc|c}
\toprule
 & \(y=1\) & \(y=2\) & \(\cdots\) & \(y=K\) & Total \((\hat{y})\) \\
\midrule
\(\hat{y}=1\) & \(C_{11}\) & \(C_{12}\) & \(\cdots\) & \(C_{1K}\) & \(\hat{N}_1\) \\
\(\hat{y}=2\) & \(C_{21}\) & \(C_{22}\) & \(\cdots\) & \(C_{2K}\) & \(\hat{N}_2\) \\
\(\vdots\)   & \(\vdots\) & \(\vdots\) & \(\ddots\) & \(\vdots\) & \(\vdots\) \\
\(\hat{y}=K\) & \(C_{K1}\) & \(C_{K2}\) & \(\cdots\) & \(C_{KK}\) & \(\hat{N}_K\) \\
\midrule
Total \((y)\) & \(N_1\) & \(N_2\) & \(\cdots\) & \(N_K\) & \(N\) \\
\bottomrule
\end{tabular}
\end{table}

Many performance metrics can be expressed directly from the entries of \(C\). Overall accuracy is
defined as
\begin{equation*}
    \mathrm{Accuracy}
    =
    \frac{1}{N}
    \sum_{k=1}^{K} C_{kk}.
\end{equation*}
For class \(k\), recall, or sensitivity, is given by
\begin{equation*}
    \mathrm{Recall}_k
    =
    \frac{C_{kk}}
    {\sum_{i=1}^{K} C_{ik}},
\end{equation*}
where the denominator corresponds to the number of samples whose true class is \(k\). Precision, or
positive predictive value (PPV), is given by
\begin{equation*}
    \mathrm{PPV}_k
    =
    \frac{C_{kk}}
    {\sum_{j=1}^{K} C_{kj}},
\end{equation*}
where the denominator corresponds to the number of samples predicted as class \(k\). 

Class-wise metrics can be aggregated into multi-class metrics using different averaging schemes. Macro
averaging assigns equal weight to each class. For recall, this yields balanced accuracy,
\begin{equation*}
    \mathrm{Recall}_{\mathrm{macro}}
    =
    \frac{1}{K}
    \sum_{k=1}^{K}
    \mathrm{Recall}_k
    =
    \frac{1}{K}
    \sum_{k=1}^{K}
    \frac{C_{kk}}{\sum_{i=1}^{K} C_{ik}}
    = \mathrm{Balanced\ Accuracy}.
\end{equation*}
Micro averaging pools all class-wise contributions before computing the metric. In single-label
multi-class classification, micro-averaged PPV reduces to ordinary accuracy,
\begin{equation*}
    \mathrm{PPV}_{\mathrm{micro}}
    =
    \frac{\sum_{k=1}^{K} C_{kk}}
    {\sum_{k=1}^{K}\sum_{j=1}^{K} C_{kj}}
    =
    \frac{\sum_{k=1}^{K} C_{kk}}{N}
    =
    \mathrm{Accuracy}.
\end{equation*}

The binary case is obtained as the special case \(K=2\), where the confusion matrix contains the familiar true positives, false positives, false negatives, and true negatives.

\subsection{Confidence-based performance estimation for binary classification} 
\label{sec:Label-free accuracy estimation for binary classification}
We first consider three confidence-based estimators that form the basis for the methods studied in this work. Average Confidence (AC)~\citep{kivimaki2025confidence, hendrycksBaselineDetectingMisclassified2018} serves as a direct confidence-based baseline for accuracy estimation, while Confidence-Based Performance Estimation (CBPE)~\citep{kivimaki2025performance} extends this idea beyond accuracy to confusion-matrix-derived metrics. Average Thresholded Confidence (ATC)~\citep{garg2021leveraging} and Difference of Confidence (DoC)~\citep{guillory2021predicting} are established estimators for label-free accuracy prediction. We introduce these methods in the binary setting before extending the same ideas to multi-class confusion-matrix estimation.

\paragraph{Average confidence (AC).}
AC~\citep{kivimaki2025confidence,hendrycksBaselineDetectingMisclassified2018} is straightforward and estimates accuracy by taking the expectation over the confidence scores associated with the prediction:
\begin{equation*}
    \widehat{\mathrm{acc}}_{\mathrm{AC}}
    =\mathbb{E}_{x\sim D_{\mathrm{test}}}[s(x)].
\end{equation*}

\paragraph{Average thresholded confidence (ATC).}
\label{sec:background_atc}
ATC \citep{garg2021leveraging} estimates target accuracy as the proportion of samples whose confidence exceeds a threshold \(\tau_{\mathrm{ATC}}\). The threshold is chosen on the validation distribution such that the expected fraction of samples above the threshold matches the observed validation accuracy,
\begin{equation*}
    \mathbb{E}_{x \sim D_{\mathrm{val}}}
    \left[
        \ind\{s(x) > \tau_{\mathrm{ATC}}\}
    \right]
    =
    \mathbb{E}_{(x,y) \sim D_{\mathrm{val}}}
    \left[
        \ind\{\hat{y}(x)=y\}
    \right].
\end{equation*}
The target accuracy is then estimated as
\begin{equation*}
    \widehat{\mathrm{acc}}_{\mathrm{ATC}}
    =
    \mathbb{E}_{x \sim D_{\mathrm{test}}}
    \left[
        \ind\{s(x) > \tau_{\mathrm{ATC}}\}
    \right].
\end{equation*}

\paragraph{Difference of confidences (DoC).}
\label{sec:background_doc}
DoC \citep{guillory2021predicting} estimates the change in accuracy from validation to target data using the change in mean confidence. The confidence shift is defined as
\begin{equation*}
    \Delta_{\mathrm{conf}}
    =
    \mathbb{E}_{x \sim D_{\mathrm{val}}}
    \left[
        s(x)
    \right]
    -
    \mathbb{E}_{x \sim D_{\mathrm{test}}}
    \left[
        s(x)
    \right].
\end{equation*}
The target accuracy is then estimated as
\begin{equation*}
    \widehat{\mathrm{acc}}_{\mathrm{DoC}}
    =
    \mathrm{acc}^{\mathrm{val}} - \Delta_{\mathrm{conf}},
\end{equation*}
where
\begin{equation*}
    \mathrm{acc}^{\mathrm{val}}
    =
    \mathbb{E}_{(x,y) \sim D_{\mathrm{val}}}
    \left[
        \ind\{\hat{y}(x)=y\}
    \right].
\end{equation*}
Thus, if the mean confidence decreases from validation to target data, DoC predicts a corresponding decrease in accuracy.
\newline\newline
These estimators are attractive because they can be applied when target labels are unavailable and rely primarily on model outputs on the target dataset. However, these estimators predict only overall accuracy, whereas clinically relevant metrics such as recall, precision, and $\mathrm{F}1$-score depend on the underlying pattern of false positives and false negatives. This motivates estimating the confusion matrix directly, rather than only a scalar accuracy. A key step in this direction is CBPE \citep{kivimaki2025performance}, which extends AC from overall accuracy to binary confusion-matrix entries.

\paragraph{Confidence-based performance estimation (CBPE).}
CBPE generalizes the average-confidence idea to confusion-matrix-based metrics \citep{kivimaki2025performance}. In the binary setting, where $\mathcal{Y}=\{0,1\}$, samples predicted as positive are either true positives or false positives, while samples predicted as negative are either true negatives or false negatives. If confidence is interpreted as the probability that the predicted label is correct, then the average confidence among positive predictions estimates the positive predictive value (PPV), and the average confidence among negative predictions estimates the negative predictive value (NPV):
\begin{equation*}
    \widehat{\mathrm{PPV}}_{\mathrm{CBPE}}
    =
    \mathbb{E}_{x \sim D_{\mathrm{test}}}[s(x) \, | \, \hat{y}(x)=1],
    \qquad
    \widehat{\mathrm{NPV}}_{\mathrm{CBPE}}
    =
    \mathbb{E}_{x\sim D_{\mathrm{test}}}[s(x)\mid\hat{y}(x)=0].
\end{equation*}
The binary confusion-matrix entries can then be estimated from the number of positive and negative target predictions:
\begin{equation}
\label{eq:cm_estimation}
\begin{split}
    \widehat{\mathrm{TP}} &= \hat{N}_1^{\mathrm{test}}\cdot \widehat{\mathrm{PPV}}_{\mathrm{CBPE}},
    \qquad
    \widehat{\mathrm{FP}} = \hat{N}_1^{\mathrm{test}} - \widehat{\mathrm{TP}}, \\
    \widehat{\mathrm{TN}} &= \hat{N}_0^{\mathrm{test}}\cdot \widehat{\mathrm{NPV}}_{\mathrm{CBPE}},
    \qquad
    \widehat{\mathrm{FN}} = \hat{N}_0^{\mathrm{test}} - \widehat{\mathrm{TN}}.
\end{split}
\end{equation}
Metrics such as accuracy, recall, precision, specificity, and $\mathrm{F}1$-score can then be computed from these estimated entries. Throughout this work, we use CBPE also when predicting accuracy; note that accuracy estimated this way is equivalent to AC.

\medskip
\noindent The estimators differ in the amount of labelled information they require. In principle, AC and CBPE can be applied directly to the unlabelled target outputs, since they estimate performance from the confidence scores themselves. ATC and DoC, in contrast, explicitly use a labelled validation set to improve the accuracy estimate, either by learning a confidence threshold or the expected difference between accuracy and mean confidence. To make the comparison consistent, we also pair CBPE estimators with post-hoc calibration methods fitted on the validation set. This allows all confidence-based estimators to make use of validation information before being applied to the unlabelled target data.

\subsection{Post-hoc model calibration methods}

We investigated several post-hoc calibration methods while keeping the
parameters and predictions of the underlying classifier fixed. All calibrators
were fitted using the in-distribution validation set and subsequently applied
to the test data. We included the original softmax probabilities as an
uncalibrated baseline (\textsc{Uncal}).

\paragraph{Temperature scaling (TS).}
TS \citep{Guo2017On} learns a single positive scalar temperature
\(T\) and transforms the model logits \(\mathbf{z}\) as
\[
    \tilde{\mathbf{p}}
    =
    \operatorname{softmax}\left(\frac{\mathbf{z}}{T}\right).
\]
The temperature was selected on the validation set by minimizing the negative
log-likelihood.

\paragraph{Class-specific temperature scaling (CSTS).}
CSTS \citep{li2022estimating} assigns a separate
temperature \(T_i\) to each predicted class \(i\). For an example with original
prediction \(\hat{y}\), calibration is performed as
\[
    \tilde{\mathbf{p}}
    =
    \operatorname{softmax}\left(
        \frac{\mathbf{z}}{T_{\hat{y}}}
    \right).
\]
The temperatures were fitted such that the mean calibrated confidence among
examples predicted as class \(i\) matched their empirical precision,
\(\mathrm{PPV}_i^{\mathrm{val}}\), on the validation set.

\paragraph{Isotonic regression (IR).}
IR \citep{zadrozny2002transforming} provides a non-parametric alternative. A
monotonically non-decreasing mapping \(g\) was fitted between the predicted
class probabilities and the corresponding one-hot encoded outcomes:
\[
    \tilde{p}_{j}
    =
    \frac{g(p_j)}
         {\sum_{k=1}^{K} g(p_k)}.
\]
Values outside the range observed in the validation set were clipped to the
nearest fitted boundary.

\section{Methods}
\subsection{Label-free confusion-matrix estimation for binary classification}
While CBPE provides a direct confidence-based estimate of the binary confusion matrix, ATC and DoC were originally introduced as accuracy estimators. To estimate metrics beyond accuracy, we adapt these two methods to estimate PPV and NPV separately for positive and negative predictions. These estimates can then be used to reconstruct the binary confusion matrix and derive any confusion-matrix-based performance metric.

\paragraph{Confusion matrix estimation via average thresholded confidence (CM-ATC).}
To extend the ATC framework towards estimating elements of the confusion matrix, we build on an idea from a previously proposed class-specific variant of ATC. \citet{li2022estimating} applied separate thresholds $\tau^{+}_{\mathrm{ATC}}$ and $\tau^{-}_{\mathrm{ATC}}$ to positive and negative predictions, but did not use these prediction sets individually to estimate the corresponding confusion-matrix entries; instead, they estimated accuracy by aggregating all samples that exceeded their respective thresholds.

Here, we propose to use the positive and negative prediction sets separately, together with their respective learned thresholds. The thresholds are chosen such that the fraction of scores above \(\tau_{\mathrm{ATC}}^{+}\) on the positive predictions equals the validation PPV, and, analogously, the fraction of scores above \(\tau_{\mathrm{ATC}}^{-}\) on the negative predictions equals the validation NPV:
\begin{equation*}
    \mathbb{E}_{x\sim D_{\mathrm{val}}}
    \left[
        \ind\{s(x)>\tau_{\mathrm{ATC}}^{+}\}
    \mid\hat{y}(x)=1\right]
    =
    \mathrm{PPV}^{\mathrm{val}},
    \quad
    \mathbb{E}_{x\sim D_{\mathrm{val}}}
    \left[
        \ind\{s(x)>\tau^-_{\mathrm{ATC}}\}\mid\hat{y}(x)=0
    \right]
    =
    \mathrm{NPV}^{\mathrm{val}}.
\end{equation*}
We then define the following estimators for PPV and NPV, analogously to the original accuracy estimator described in Sec.~\ref{sec:background_atc}:
\begin{equation*}
\begin{split}
    \widehat{\mathrm{PPV}}_{\mathrm{CM\text{-}ATC}}
    &=
    \mathbb{E}_{x\sim D_{\mathrm{test}}}
    \left[
        \ind\{s(x)>\tau_{\mathrm{ATC}}^{+}\}\mid\hat{y}(x)=1
    \right],
    \\
    \widehat{\mathrm{NPV}}_{\mathrm{CM\text{-}ATC}}
    &=
    \mathbb{E}_{x\sim D_{\mathrm{test}}}
    \left[
        \ind\{s(x)>\tau_{\mathrm{ATC}}^{-}\}\mid\hat{y}(x)=0
    \right].
\end{split}
\end{equation*}
With estimates for PPV and NPV, we estimate the binary confusion matrix through Eq.~\eqref{eq:cm_estimation} and can subsequently compute any confusion-matrix-based metric of interest.

\paragraph{Confusion matrix estimation via difference of confidences (CM-DoC).}
Similarly to the ATC variant, \citet{li2022estimating} extended DoC by applying the correction separately to positive and negative predicted samples before estimating test accuracy. For the positive prediction set, the confidence scores are corrected using the gap between the validation PPV and the mean confidence on the positive predictions. Analogously, for the negative prediction set, the scores are corrected using the gap between the validation NPV and the mean confidence on the negative predictions.

Following the approach of CM-ATC, we use these class-specific confidence shifts to estimate PPV and NPV separately, and thereby obtain estimates of the binary confusion-matrix entries. We define the class-specific confidence shift as
\begin{equation*}
\begin{split}
    \Delta_{\mathrm{conf}}^+
    &=
    \mathbb{E}_{x\sim D_{\mathrm{val}}}[s(x)\mid\hat{y}(x)=1]
    -
    \mathbb{E}_{x\sim D_{\mathrm{test}}}[s(x)\mid\hat{y}(x)=1]\\
    \Delta_{\mathrm{conf}}^-
    &=
    \mathbb{E}_{x\sim D_{\mathrm{val}}}[s(x)\mid\hat{y}(x)=0]
    -
    \mathbb{E}_{x\sim D_{\mathrm{test}}}[s(x)\mid\hat{y}(x)=0],
\end{split}
\end{equation*}
for positive and negative predictions, respectively.
Using the realized \(\mathrm{PPV}^{\mathrm{val}}\) and \(\mathrm{NPV}^{\mathrm{val}}\) on the validation set, we estimate the target PPV and NPV as
\begin{equation*}
    \widehat{\mathrm{PPV}}_{\mathrm{CM\text{-}DoC}}
    =
    \mathrm{PPV}^{\mathrm{val}} - \Delta_{\mathrm{conf}}^+,
    \qquad
    \widehat{\mathrm{NPV}}_{\mathrm{CM\text{-}DoC}}
    =
    \mathrm{NPV}^{\mathrm{val}} - \Delta_{\mathrm{conf}}^-.
\end{equation*}
From these estimates, we again obtain the binary confusion-matrix estimates using Eq.~\eqref{eq:cm_estimation} and compute the metrics of interest.
\medskip\noindent
However, these approaches, together with CBPE, remain restricted to the binary setting. They do not yet provide a general multi-class formulation for estimating confusion-matrix entries and derived metrics under distribution shift. This limitation motivates a multi-class extension.

\subsection{Label-free confusion-matrix estimation for multi-class classification}
Estimating the confusion matrix in the multi-class setting requires a generalization of the binary methods introduced above. In the binary case, estimating PPV and NPV is sufficient to recover the four entries of the confusion matrix, because each false positive or false negative can only belong to the other class. In contrast, in the multi-class setting, an incorrect prediction for class \(i\) may originate from any true class \(j \neq i\). Thus, estimating whether a prediction is correct is not sufficient; we also need to estimate how the errors are distributed across the remaining classes.
This distinction is important because many clinically relevant metrics are class-specific. For example, recall for class \(k\) requires the number of true samples \(N_k\), or equivalently the total number of false negatives for that class. These quantities cannot be recovered from class-wise correctness estimates alone. Instead, they require estimates of the off-diagonal confusion-matrix entries \(C_{ij}\), which specify how often samples from true class \(j\) are predicted as class \(i\). Therefore, multi-class label-free performance estimation requires estimating the full confusion matrix rather than only class-wise predictive values.

\paragraph{Confusion matrix estimation via CBPE.}
CBPE can be generalized to the multi-class setting by using the full predicted probability vector rather than only the confidence assigned to the predicted class. For each predicted class \(i\), we estimate how its predictions are distributed across the true classes by averaging the predicted probabilities within the subset of samples assigned to class \(i\). This yields the confusion-matrix estimate
\begin{equation*}
    \widehat{C}_{ij}^{\mathrm{CBPE}}
    =
    \sum_{x \in D_{\mathrm{test}}}
    \ind\{\hat{y}(x)=i\}\,p_j(x),
\end{equation*}
or equivalently,
\begin{equation*}
    \widehat{C}_{ij}^{\mathrm{CBPE}}
    =
    \hat{N}_i^{\mathrm{test}}
    \cdot
    \mathbb{E}_{x\sim D_{\mathrm{test}}}
    \left[
        p_j(x)
        \mid
        \hat{y}(x)=i
    \right],
\end{equation*}
where \(\hat{N}_i^{\mathrm{test}}\) denotes the number of target samples predicted as class \(i\).
For \(i=j\), this estimate reduces to the same principle as binary CBPE: among samples predicted as class \(i\), the predicted probability \(p_i(x)\) is treated as the probability that the prediction is correct. For \(i\neq j\), the remaining probability mass is used to estimate how errors are distributed across the other true classes, which is the additional information required.

\paragraph{Confusion matrix estimation via CM-DoC.}
CM-DoC estimates each multi-class confusion-matrix entry by learning a class-pair-specific confidence shift:

\begin{equation*}
    \Delta_{\mathrm{conf}}^{ij}
    =
    \mathbb{E}_{x\sim D_{\mathrm{val}}}
    \left[
        p_j(x)
        \mid
        \hat{y}(x)=i
    \right]-
        \mathbb{E}_{x\sim D_{\mathrm{test}}}
        \left[
            p_j(x)
            \mid
            \hat{y}(x)=i
        \right].
\end{equation*}

For each predicted class \(i\) and possible true class \(j\), the target confusion-matrix entry is estimated as

\begin{equation*}
    \widehat{C}_{ij}^{\mathrm{CM\text{-}DoC}}
    =
    \hat{N}_i^{\mathrm{test}}
    \left(
        \frac{C_{ij}^{\mathrm{val}}}{\hat{N}_i^{\mathrm{val}}}
        -
        \Delta_{\mathrm{conf}}^{ij}
    \right),
\end{equation*}
where \(C_{ij}^{\mathrm{val}}\) denotes the validation confusion-matrix entry for samples predicted as class \(i\) and belonging to true class \(j\), and \(\hat{N}_i^{\mathrm{val}}\) is the number of validation samples predicted as class \(i\).
Once all entries \(\widehat{C}_{ij}^{\mathrm{CM\text{-}DoC}}\) are estimated, any multi-class confusion-matrix-based metric can be computed.

\paragraph{Confusion matrix estimation via CM-ATC.}
CM-ATC estimates each multi-class confusion-matrix entry by learning a class-pair-specific threshold on the validation set. For each predicted class \(i\) and possible true class \(j\), we first calculate the validation proportion of samples predicted as class \(i\) that belong to class \(j\):
\begin{equation*}
    r_{ij}^{\mathrm{val}}
    =
    \frac{C_{ij}^{\mathrm{val}}}{\hat{N}_i^{\mathrm{val}}},
\end{equation*}
where \(C_{ij}^{\mathrm{val}}\) denotes the validation confusion-matrix entry for samples predicted as class \(i\) and belonging to true class \(j\), and \(\hat{N}_i^{\mathrm{val}}\) is the number of validation samples predicted as class \(i\).

We then choose a threshold \(\tau_{\mathrm{ATC}}^{ij}\) on the predicted class-\(j\) probabilities among samples with \(\hat{y}=i\), such that the fraction of validation samples above the threshold matches \(r_{ij}^{\mathrm{val}}\):
\begin{equation*}
    \mathbb{E}_{x\sim D_{\mathrm{val}}}
    \left[
        \ind\{p_j(x) \ge \tau_{\mathrm{ATC}}^{ij}\}
        \mid
        \hat{y}(x)=i
    \right]
    =
    r_{ij}^{\mathrm{val}}.
\end{equation*}

The learned threshold is then applied to the target samples predicted as class \(i\). The corresponding confusion-matrix entry is estimated as
\begin{equation*}
    \widehat{C}_{ij}^{\mathrm{CM\text{-}ATC}}
    =\hat{N}_i^{\mathrm{test}}
    \cdot
    \mathbb{E}_{x\sim D_{\mathrm{test}}}
    \left[
        \ind\{p_j(x)\ge \tau_{\mathrm{ATC}}^{ij}\}
        \mid
        \hat{y}(x)=i
    \right].
\end{equation*}

Thus, CM-ATC assumes that the threshold learned on the validation distribution transfers to the target distribution within each predicted class. %

\subsection{Calibration tailored for confusion-matrix estimation}
With the estimators extended to multi-class performance prediction, we can now introduce a calibration method specifically tailored to improve confusion-matrix estimation. In the binary setting, class-specific temperature scaling~\citep{li2022estimating} aims to calibrate positive and negative predictions such that the resulting confidence scores better reflect PPV and NPV. We extend this idea to the multi-class setting by learning class-specific calibration parameters that improve the estimation of the full confusion matrix and, consequently, of the performance metrics derived from it.

\paragraph{Bias-augmented class-specific temperature scaling (BCSTS).}
Because CSTS only rescales the logits, it fails to match predictive values below the smallest confidence it can assign to the predicted class. With softmax, this lower bound is one divided by the number of classes.
 We therefore introduce a bias-augmented variant of CSTS, which we use in place of CSTS throughout this work. As in CSTS, a scalar
temperature \(T_{\hat{y}}\) is selected by the original prediction \(\hat{y}\)
and applied to the whole logit vector. In addition, BCSTS learns an additive
bias \(b_j\) for each output class \(j\), shared across all predicted classes.
The calibrated probabilities are
\[
    \tilde{\mathbf{p}}
    =
    \operatorname{softmax}\left(
        \frac{\mathbf{z}}{T_{\hat{y}}} + \mathbf{b}
    \right),
    \qquad
    \sum_{j=1}^{K} b_j = 0,
\]
where \(T_{\hat{y}}>0\) is the temperature of the predicted class and
\(\mathbf{b}=[b_1,\ldots,b_K]\) is centred, because adding the same constant to all biases leaves the softmax unchanged. As for CSTS, the
parameters are fitted by matching, within each predicted-class group \(i\),
the mean calibrated probability of class \(i\) to the validation
\(\mathrm{PPV}_i^{\mathrm{val}}\).

\paragraph{Confusion matrix temperature scaling (CM-TS).}
For multi-class settings, we propose to learn a separate temperature and additive bias for every combination of predicted and output class. Let \(T_{\hat{y},j}\) and \(b_{\hat{y},j}\) denote the temperature and bias applied to output class \(j\) when the original prediction is \(\hat{y}\). The calibrated
probabilities are
\[
    \tilde{\mathbf{p}}
    =
    \operatorname{softmax}\left(
        \frac{\mathbf{z}-\bar{z}}{\mathbf{T}_{\hat{y}}}
        + \mathbf{b}_{\hat{y}}
    \right),
\]
where \(\mathbf{T}_{\hat{y}}=[T_{\hat{y},1},\dots,T_{\hat{y},K}]\), \(\mathbf{b}_{\hat{y}}=[b_{\hat{y},1},\dots,b_{\hat{y},K}]\), \(\bar{z}\) is the mean logit of the example, and division is performed element-wise. 
The parameters are fitted by matching the mean calibrated
probability vector within each predicted-class group to the corresponding
validation proportions \(r_{ij}^{\mathrm{val}}\), and the biases are centred within each predicted-class group.

\paragraph{Relation between calibrators and estimators.}
\label{sec:relation_cmdoc}
The class-specific and matrix calibrators are fitted such that, on the validation set, the mean calibrated probability of class \(j\) among samples predicted as class \(i\) matches \(r_{ij}^{\mathrm{val}}=C_{ij}^{\mathrm{val}}/\hat{N}_i^{\mathrm{val}}\), either for the diagonal entries alone or for the entire confusion matrix. If this fit is exact, the corresponding validation correction term in CM-DoC vanishes:
\begin{equation*}
    \frac{C_{ij}^{\mathrm{val}}}{\hat{N}_i^{\mathrm{val}}}
    -
    \mathbb{E}_{x\sim D_{\mathrm{val}}}
    \left[\tilde{p}_j(x)\mid\hat{y}(x)=i\right]
    = 0.
\end{equation*}
Consequently, under exact matching of these calibration targets, CM-DoC and CBPE yield identical estimates for the corresponding confusion-matrix entries. In binary classification, matching the diagonal entries is sufficient to recover the full confusion matrix, as the off-diagonal entries follow from the predicted-class counts. In multi-class classification, equivalence of the full confusion matrix requires matching all class-pair targets, as targeted by CM-TS.

\subsection{Mitigating distribution shifts: shift-aware calibration correction}
\label{sec:shift_aware_mitigation}
A shared limitation of confidence-based performance estimators is that their reliability depends on the relationship between model confidence and correctness. For AC and CBPE, this dependence is direct: their estimates are only as reliable as the calibration of the confidence scores. For (CM-)ATC and (CM-)DoC, fitting the parameters of the performance estimators on the validation set can improve the estimate, but the learned threshold or confidence–accuracy relationship must still transfer from the validation set to the deployment setting. Under distribution shift, this transfer is not guaranteed, and changes in calibration can therefore lead to biased estimates of target performance. This motivates studying when confidence-based estimators fail under shift and whether shift-aware calibration or correction strategies can recover reliable estimates.

Recall that \(p\) and \(q\) denote the development and deployment distributions, respectively. In medical imaging, the classification problem is often considered anti-causal: the disease state gives rise to image manifestations, while the classifier maps the observed image back to a label~\citep{castroCausalityMattersMedical2020}. We therefore use the factorization
\begin{equation*}
    p(x,u,y)=p(y)p(u\mid y)p(x\mid u),
\end{equation*}
where \(p(y)\) denotes the class prior, \(p(u\mid y)\) the disease manifestation \(u\) given the label, and \(p(x\mid u)\) the image acquisition process. In the following, we assume that the disease manifestation remains unchanged, \(p(u\mid y)=q(u\mid y)\), and focus on two shifts: prevalence shift, where \(p(y)\neq q(y)\), and acquisition shift, where \(p(x\mid u)\neq q(x\mid u)\).

\paragraph{Prevalence shift.}
Under prevalence shift, the class priors differ between development and deployment, while the class-conditional image distribution is assumed to remain stable. This can change the calibration of predicted probabilities on the deployment data, even if the model was well calibrated on the validation distribution. If the target priors \(q(y)\) are known or can be estimated, Bayes' rule gives \(q(y \mid x) \propto p(y \mid x)\,q(y)/p(y)\), i.e. the target posterior is obtained by reweighting the source posterior with the ratio of target and source class priors and renormalizing.

We apply this prior correction to the scores \(\tilde{\mathbf{p}}_n\) of each target sample \(n\), obtained from the respective calibration method (including the uncalibrated model outputs) and used as an estimate of the source posterior. The recalibrated scores used by the performance estimators are
\begin{equation*}
\tilde{p}'_{n,j}
= \frac{\tilde{p}_{n,j}\, \frac{q(y=j)}{p(y=j)}}
{\sum_{k=1}^{K} \tilde{p}_{n,k}\, \frac{q(y=k)}{p(y=k)}} ,
\qquad j=1,\dots,K.
\end{equation*}
In practice, however, the target priors \(q(y)\) are not directly available when the deployment dataset is unlabelled. They may instead be estimated or inferred from reliable domain knowledge~\citep{Lipton2018Detecting,Alexandari2020Maximum,González2024Binary}.

\paragraph{Acquisition shift.}
Under acquisition shift, the imaging conditions change between validation and deployment, while the class prior and disease manifestation are assumed to remain stable. In medical imaging, this may correspond to differences in scanner hardware, acquisition protocols, patient population, or imaging sites. Such changes can alter the relationship between confidence and correctness, causing calibration learned globally on the validation distribution to no longer transfer to the deployment data.
We use an instance of subgroup shift with preserved disease prevalence as a form of acquisition shift. 
We assume full support overlap: every deployment image lies within the support of the validation distribution, and the shift manifests solely through a change in subgroup proportions. 
If the axes along which the acquisition shift occurs are known, this information can be used to calibrate the model separately within predefined subgroups rather than globally across the entire validation set~\citep{Yu2022Robust}.

For the acquisition-shift experiments, the subgroup variable
\(M\in\{0,1\}\) indicated whether sample $n$ was inside or outside the subgroup. Each target sample was calibrated using the calibrator fitted for its corresponding subgroup:
\[
    \tilde{\mathbf{p}}_n
    =
    \mathcal{C}_{M_n}\left(\mathbf{z}_n,\hat{y}_n\right)
    =
    \begin{cases}
        \mathcal{C}_{0}\left(\mathbf{z}_n,\hat{y}_n\right),
        & M_n=0, \\[2mm]
        \mathcal{C}_{1}\left(\mathbf{z}_n,\hat{y}_n\right),
        & M_n=1,
    \end{cases}
\]
where \(\mathcal{C}_0\) and \(\mathcal{C}_1\) denote the calibrators fitted to
examples outside and inside the subgroup, respectively.

\section{Experiments}

\subsection{Data}
\label{sec:data}
We used two public medical imaging datasets: one for binary 
chest-radiograph classification and one for three-class retinal-fundus 
classification. Each dataset was divided into training, validation, and test 
splits. We fitted the performance metric estimators and calibrators on the validation set only. The test split served as the sampling pool for the shifted test sets described in 
Sec.~\ref{sec:shift_protocols}. Additional details on the datasets are given in Appendix~\ref{app:training}.

\paragraph{CheXpert Plus.}
For the binary task, we used CheXpert
Plus~\citep{chambonCheXpertAugmentingLarge2024,chexpertplus_dataset2024}, of which we used the
$223{,}228$ chest radiographs from $64{,}525$ patients of the official training split, divided at the patient level into 
train/validation/test in an 80/10/10 ratio. The task was to detect pleural 
effusion. Uncertain ($-1$) and missing labels were treated as negative. The 
prevalence of pleural effusion was stable across splits at about $40\%$.

\paragraph{EyePACS.}
For the multi-class task, we used the $35{,}126$ labelled fundus photographs
of the EyePACS diabetic retinopathy (DR) 
dataset~\citep{eyepacs}, divided at the image level into train/validation/test in a 70/15/15
ratio. From the training split, $7.5\%$ of the dataset was held out for checkpoint selection (Appendix~\ref{app:training}). Each image is graded on the five-level international scale (0: no DR, 
1: mild, 2: moderate, 3: severe, 4: proliferative DR). Grades 2--4 were 
merged into a single moderate-or-worse class, resulting in three classes: no DR, 
mild DR, and referable DR. This merging was motivated by the severe 
class imbalance in the original five-level grading, where grades 3 and 4 
each represent only a small fraction of images. The resulting distribution 
remains skewed, with $73.5\%$ no DR, $7.0\%$ mild DR, and $19.6\%$ 
referable DR in every split.

\subsection{Models and Calibration}
\label{sec:models_calibration}
For the classifiers, we used a ResNet-50 backbone initialized with 
ImageNet weights and a linear classification head, following the protocol in Appendix~\ref{app:training}.
All post-hoc calibrators were fitted on the validation split with network weights fixed. We considered 
the following calibration methods: uncalibrated softmax scores 
(\textsc{Uncal.}), temperature scaling (TS), isotonic regression (IR), and the bias-augmented variant of class-specific temperature scaling
(BCSTS). For the multi-class experiments, we additionally included confusion
matrix temperature scaling (CM-TS).

\subsection{Evaluation and shift protocols}
\label{sec:shift_protocols}
We evaluated the estimators under two shift scenarios: prevalence shift and 
acquisition shift. For each scenario, we constructed test sets of $2{,}000$ 
examples at 19 equally spaced shift levels, $\alpha\in\{0.05,\ldots,0.95\}$. At 
each level, 20 independent resampled test sets were drawn from the test split, and metrics were averaged across resamples. Images were drawn without replacement, except for EyePACS at the strong shift levels, because the test split contains too few images of the minority classes and subgroups.

We assessed the estimators on uncalibrated model scores, on post-hoc 
calibrated scores, and on scores additionally corrected by the shift-aware 
mitigations described in Sec.~\ref{sec:shift_aware_mitigation}. We compared CBPE with CM-ATC and CM-DoC as confusion-matrix estimators. In 
the binary setting, we evaluated estimated and realized accuracy, PPV, NPV, 
and balanced accuracy, covering both prevalence-dependent and 
prevalence-independent metrics. In the multi-class setting, we report class-specific PPV and recall together with aggregated PPV (micro-averaged, equivalent to overall accuracy) and macro recall (balanced accuracy). Model calibration was additionally 
monitored using the root Brier score (RBS) and expected calibration error 
(ECE) (further information is provided in Appendix~\ref{app:calibration_under_shift}).

To test whether shift-aware mitigation improves on standard calibration, we
compared, for each estimator and setting, the mean absolute error (MAE) averaged over all reported
metrics and shift levels obtained with shift-aware mitigation (BCSTS in the binary
and CM-TS in the multi-class setting; under prevalence shift with oracle and with
EM-estimated priors) with that of the best standard calibration without mitigation.
We used a paired bootstrap over the test images ($2{,}000$
replicates~\citep{Efron1993Bootstrap}; Appendix~\ref{app:stat_tests}) and adjusted
the $p$-values of all 18 tests with the Holm--Bonferroni procedure~\citep{Holm1979Simple}.
Reported $p$-values are Holm-adjusted, and $\pm$ values are bootstrap standard
errors.
\label{sec:statistical_analysis}

\subsubsection{Prevalence Shift}
\label{sec:prevalence_shift}
Prevalence-shift test sets were obtained by resampling the original test 
splits to achieve the desired target class distribution. For CheXpert Plus, the shift level $\alpha$ directly specifies the 
positive-class prevalence, $q_\alpha(Y=1)=\alpha$. For EyePACS, the target 
distribution interpolates between the in-distribution class prior $p(y)$ and an equal split of the two disease classes,
$
q_\alpha(y) = (1-\alpha)\,p(y) + \alpha\,[0,\tfrac{1}{2},\tfrac{1}{2}].
$

For the shift-aware setting, the prior correction of 
Sec.~\ref{sec:shift_aware_mitigation} was applied separately to each 
resampled test set, after post-hoc calibration and before performance 
estimation. The source priors $p(y)$ in the prior correction were taken 
from the validation set, on which the calibrators were fitted. The correction only 
adjusted the scores passed to the estimators: the predicted class of each 
sample, and hence the realized metrics, remained those of the uncalibrated 
model. We considered two sources for the target priors $q(y)$. First, we used the 
ground-truth target priors as an oracle intervention to isolate the effect 
of performance estimation from errors introduced during prior estimation. This represents a best-case setting in which the target 
prevalences are assumed to be known exactly, whether through perfect 
quantification or reliable domain knowledge. It therefore allows us to 
assess whether accurate class-prior information is, in principle, sufficient 
to restore reliable label-free estimation of clinically relevant performance 
metrics. Second, to assess the setting without oracle knowledge, we estimated the
target priors from the unlabelled deployment data using
expectation-maximization (EM)~\citep{Saerens2002Adjusting}. 

\subsubsection{Acquisition Shift}
We generated test sets under acquisition shift by assigning each sample a subgroup label $M\in\{0,1\}$ and resampling the original test splits to vary the proportion of the two subgroups. The shift level $\alpha$ specified the subgroup shift through the proportion of samples belonging to the $M=1$ subgroup:
\[
q_\alpha(M=1)=\alpha, \qquad q_\alpha(M=0)=1-\alpha.
\]
To isolate the effect of acquisition shift, we kept class prevalence fixed across subgroups, thereby preserving the class priors across the resampled test sets. 
This construction follows our earlier framing of subgroup shift~\citep{Koch2022Hidden}: the proportions of subgroups that are present in both the development and the deployment data change, while the data distribution within each subgroup remains unchanged, i.e.\ $p(x, y \mid M) = q(x, y \mid M)$ but $p(M) \neq q(M)$. Such shifts are clinically common, for example when the mix of sites, scanners, or acquisition protocols changes after deployment. Because every deployment image still lies within the support of the development distribution, subgroup shifts are difficult to detect with out-of-distribution detection methods~\citep{Koch2022Hidden}.

For the shift-aware setting, subgroup-specific calibration was applied prior to performance estimation, replacing standard, global post-hoc calibration. Calibrators were fitted separately for each subgroup on the validation set, and each deployment sample was calibrated using the calibrator corresponding to its subgroup.
In our experiments, $M$ is a synthetic subgroup attribute. In practice, it corresponds to a property such as the site ID, the scanner model, or the acquisition protocol. We assume that $M$ is recorded together with each image and is therefore available as observed metadata in both the validation and the deployment data. This is what makes subgroup-specific calibration applicable at deployment.

To induce substantial performance deterioration under acquisition shift, we introduced a spurious correlation between an image artefact $A$ and the ground-truth label, with a positive correlation in subgroup $M=1$ and a negative correlation in subgroup $M=0$. For CheXpert Plus, a hyperintensity artefact~\citep{sun2023right} was added and for EyePACS, each class was spuriously associated with a magenta square patch at a fixed, class-specific image location. For training and validation (in-distribution), subgroup 1 accounted for 80\% of the samples. Training the models on these artefact-augmented datasets encouraged reliance on the spurious correlation, resulting in better classification performance on subgroup 1 than on subgroup 0. Consequently, model performance deteriorated as the shift level $\alpha$ decreased.

\begin{figure}[p]
    \centering
    \begin{subfigure}{\textwidth}
        \centering
        \includegraphics[width=\linewidth,height=0.39\textheight,keepaspectratio]
        {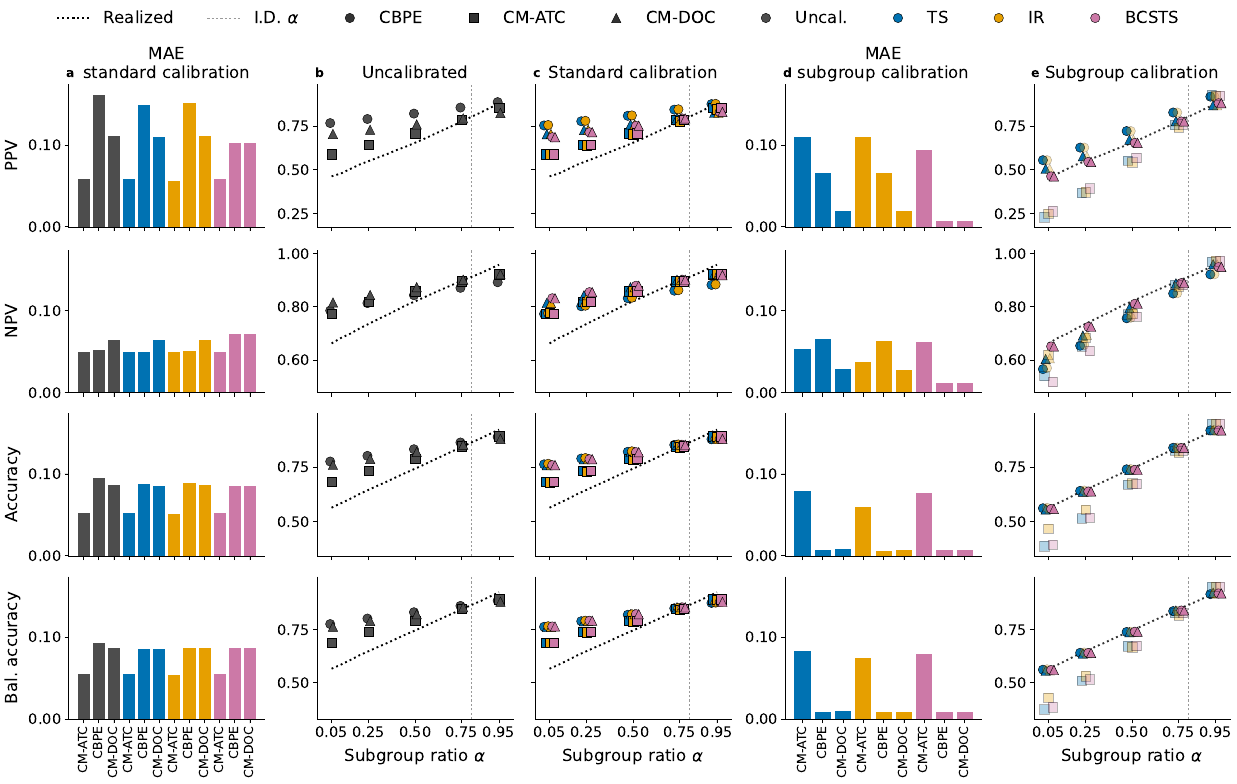}
        \caption{Acquisition shift.}
        \label{fig:binary_acquisition_shift}
    \end{subfigure}
    \hfill
    \begin{subfigure}{\textwidth}
        \centering
        \includegraphics[width=\linewidth,height=0.39\textheight,keepaspectratio]
        {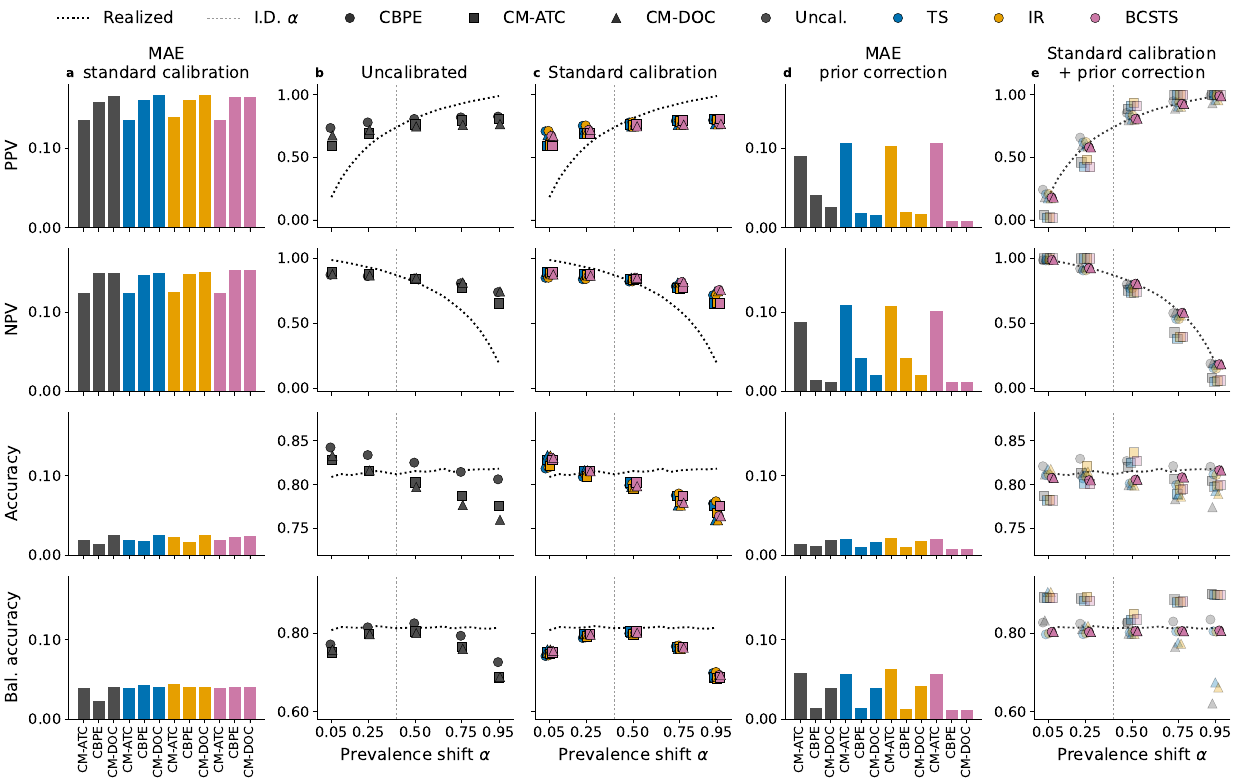}
        \caption{Prevalence shift.}
        \label{fig:binary_prevalence_shift}
    \end{subfigure}
    \caption{Binary performance estimation under distribution shifts.
    \textbf{(A) Acquisition shift:} test sets were resampled to vary the ratio of two subgroups. \textbf{(B) Prevalence shift:} test sets were resampled to vary the class
    prevalences. Rows show positive and negative predictive values (PPV and NPV, respectively), accuracy, and balanced accuracy.
    Dotted black curves indicate realized performance on the resampled test sets.
    Markers indicate performance-estimation methods: CBPE (circle), CM-ATC
    (square), and CM-DoC (triangle). Colours indicate calibration methods:
    uncalibrated scores (grey), temperature scaling (TS; blue), isotonic regression (IR; yellow), and
    bias-augmented CSTS (BCSTS; pink). Bar plots show the mean absolute error (MAE)
    between estimated and realized performance across the evaluated shift levels;
    lower values indicate better estimation. Markers display five selected shift levels.}
    \label{fig:binary_shift_failure_modes}
\end{figure}
\clearpage

\section{Results}
\subsection{Confidence-based estimators fail under distribution shift}
\label{sec:results_failure}
\begin{figure}[p]
    \centering
    \begin{subfigure}[t]{\textwidth}
        \centering
        \includegraphics[width=\linewidth,height=0.37\textheight,keepaspectratio]
        {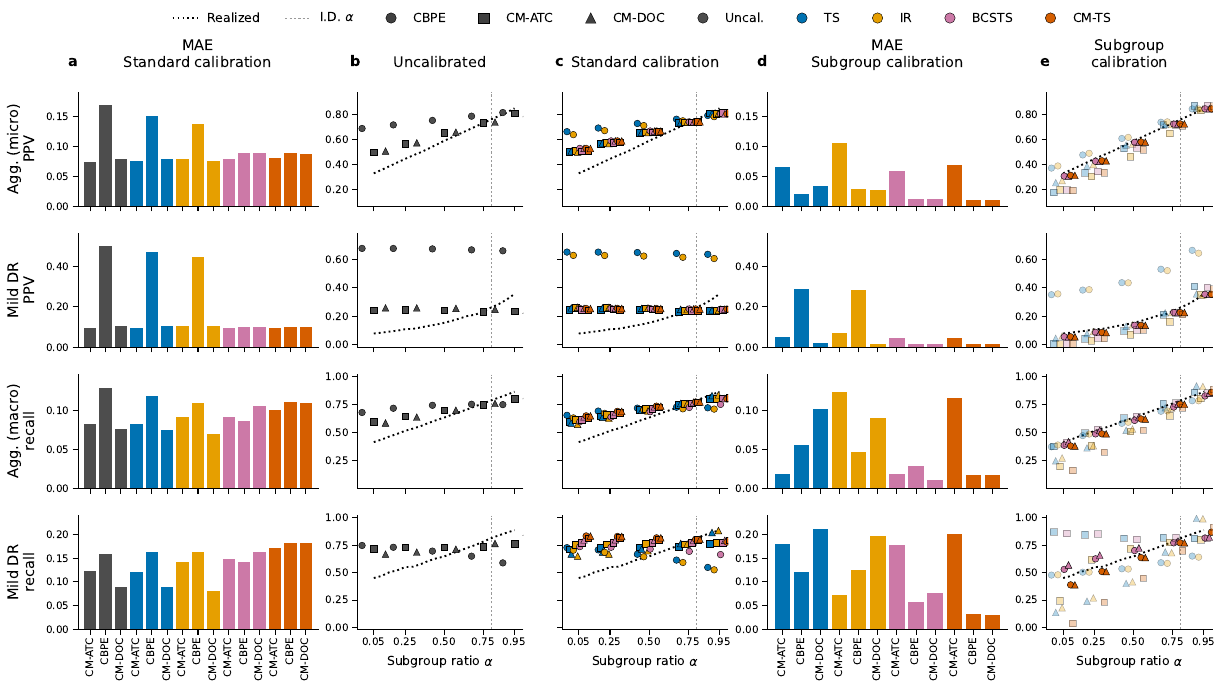}
        \caption{Acquisition shift.}
        \label{fig:multiclass_acquisition_shift}
    \end{subfigure}
    \hfill
    \begin{subfigure}[t]{\textwidth}
        \centering
        \includegraphics[width=\linewidth,height=0.37\textheight,keepaspectratio]
        {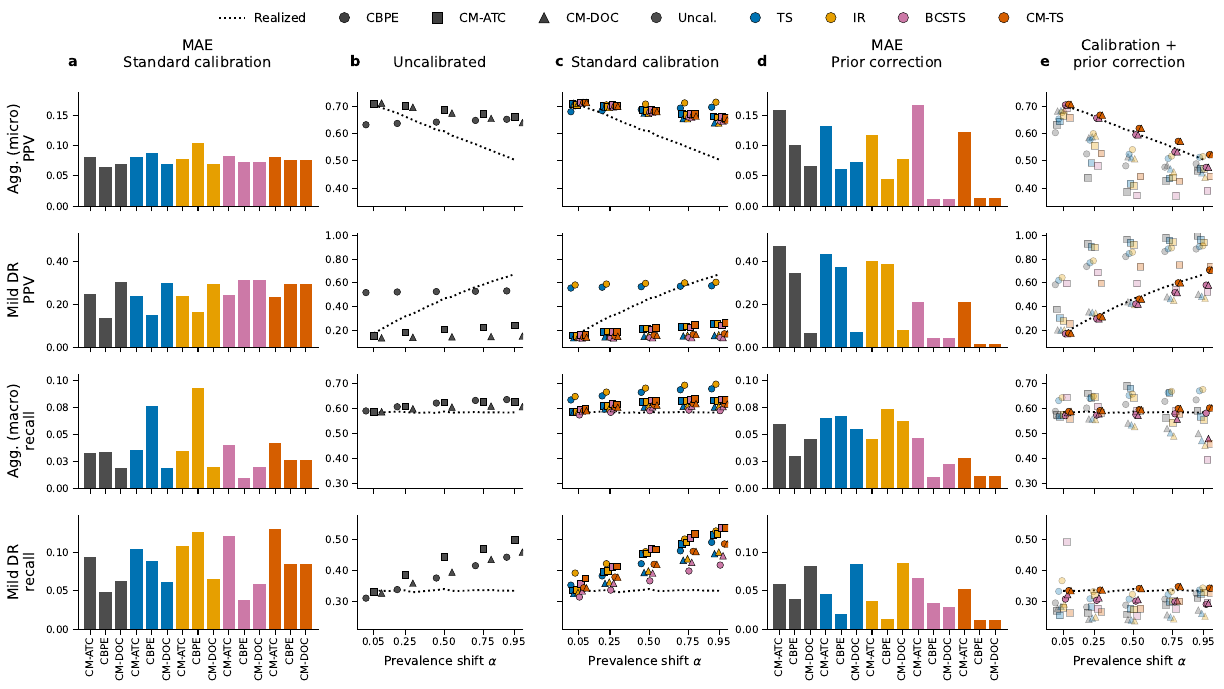}
        \caption{Prevalence shift.}
        \label{fig:multiclass_prevalence_shift}
    \end{subfigure}
    \caption{Multi-class performance estimation under distribution shifts on EyePACS (three-class diabetic-retinopathy grading). \textbf{(A) Acquisition shift:} test sets were resampled to vary the ratio of two subgroups $\alpha$. \textbf{(B) Prevalence shift:} test sets were resampled to shift the class distribution from the empirical test distribution towards an equal split of mild and referable DR. Rows show aggregated PPV (micro-averaged, equivalent to accuracy), mild-DR PPV, macro recall (balanced accuracy), and mild-DR recall; PPV and recall for all classes are shown in Appendix~\ref{app:full_multiclass_metrics}. Dotted black curves indicate realized performance on the resampled test sets. Markers indicate performance-estimation methods: CBPE (circle), CM-ATC (square), and CM-DoC (triangle). Colours indicate calibration methods: uncalibrated scores (grey), temperature scaling (TS; blue), isotonic regression (IR; yellow), bias-augmented CSTS (BCSTS; pink), and confusion-matrix temperature scaling (CM-TS; orange). Bar plots show the mean absolute error (MAE) between estimated and realized performance across the evaluated shift levels; lower values indicate better estimation. Markers display five selected shift levels.}
    \label{fig:multiclass_shift}
\end{figure}

Figures~\ref{fig:binary_shift_failure_modes} and~\ref{fig:multiclass_shift} show how well the performance estimators follow realized performance under acquisition and prevalence shifts in the binary and multi-class settings.
In all contexts (binary and multi-class, prevalence and acquisition shifts), the estimators failed to reliably predict the realized performance (columns \textbf{b--c} in Fig.~\ref{fig:binary_shift_failure_modes} and~\ref{fig:multiclass_shift}). The mean absolute errors (MAEs) in column~\textbf{a} of each subfigure summarize these discrepancies across the evaluated shift strengths, and the individual failure modes are discussed in more detail below.

\paragraph{Acquisition shift in the binary setting.}
Under acquisition shift (Fig.~\ref{fig:binary_acquisition_shift}), realized performance declined across all four metrics as the subgroup ratio $\alpha$ decreased and the model lost access to its learned shortcuts (black dotted curves in columns~\textbf{b--c}). Estimates from uncalibrated scores (grey markers in column~\textbf{b}) captured this trend but systematically overestimated performance at low subgroup ratios $\alpha$ and underestimated it at high values, crossing the realized curves near the in-distribution setting of $\alpha\approx0.8$ (vertical grey dotted line). Standard post-hoc calibration did not remove this bias (coloured bars in column~\textbf{a} and markers in column~\textbf{c}). In this setting, the estimator CM-ATC performed best in all metrics (rows), but did not benefit from calibration at all, resulting in an estimation error of approx. $\text{MAE}=0.05$ for all metrics.

\paragraph{Prevalence shift in the binary setting.} The performance estimators were not robust to prevalence shift (Fig.~\ref{fig:binary_prevalence_shift}), and similarly to the acquisition shift results, standard post-hoc calibration could not mitigate this. The black dotted curves in columns~\textbf{b--c} show how realized performance depends on target class prevalence. PPV increased with the positive class prevalence $\alpha$ (first row), whereas NPV decreased (second row). Accuracy is also prevalence dependent but changed only slightly in this experiment (third row), while balanced accuracy, which is prevalence independent, remained approximately constant (fourth row). Estimates were generally closest to the realized curves near the source prevalence of $\alpha\approx0.4$ (vertical grey dotted line). Away from this setting, both uncalibrated estimates (grey markers in column~\textbf{b}) and post-hoc calibrated estimates (coloured markers in column~\textbf{c}) understated the pronounced changes in PPV and NPV, while suggesting larger changes in accuracy and balanced accuracy than occurred. The MAE bars in column~\textbf{a} summarize the estimation errors: as with acquisition shift, calibration did not remove the bias induced by prevalence shift.

\paragraph{Multi-class shifts.}
In the multi-class setting, the results were qualitatively similar to the binary case: again, neither the raw nor calibrated performance estimators were robust to distribution shifts. Under acquisition shift (Fig.~\ref{fig:multiclass_acquisition_shift}), all metrics decreased as the subgroup ratio $\alpha$ fell below the in-distribution value of $\alpha=0.8$ (black dotted curves in columns~\textbf{b--c}; vertical grey line), and neither uncalibrated (grey markers, column~\textbf{b}) nor post-hoc calibrated estimates (coloured markers, column~\textbf{c}) consistently tracked this decrease. Under prevalence shift (Fig.~\ref{fig:multiclass_prevalence_shift}), the estimates again failed to follow the prevalence-dependent metrics while suggesting changes in prevalence-independent ones. Realized accuracy decreased and realized mild-DR PPV increased sharply with the shift, but many estimates remained nearly constant (first and second rows). Realized recall, in contrast, does not depend on the class prevalences and remained constant, yet many mild-DR recall estimates increased with the shift strength (fourth row). These discrepancies persisted after standard post-hoc calibration (column~\textbf{c}). Estimates for all classes are shown in Appendix~\ref{app:full_multiclass_metrics}.

\clearpage

\subsection{Shift-aware mitigation recovers reliable performance estimates}
\label{sec:results_mitigation}
Standard post-hoc model calibration did not yield reliable estimates under any of the shifts considered. We therefore investigated whether shift-aware mitigation could restore the reliability of the estimators. We applied subgroup calibration for acquisition shift and prior correction for prevalence shift to recalibrate the model output scores before calculating the performance metric estimates. Columns~\textbf{d--e} of Figs.~\ref{fig:binary_shift_failure_modes} and~\ref{fig:multiclass_shift} show the results for the binary and multi-class settings, respectively. The numerical MAE of every estimator--calibrator combination is reported in Appendix~\ref{app:per_metric_mae}, and the estimates for all classes in Appendix~\ref{app:full_multiclass_metrics}.

\paragraph{Acquisition shift.} 
Subgroup calibration substantially reduced the systematic performance estimation errors across shift ranges in the binary setting for the CBPE and CM-DoC estimators (Fig.~\ref{fig:binary_acquisition_shift}, columns~\textbf{c} and~\textbf{e}; \(p < 0.01\) for subgroup BCSTS against the best standard calibration, Sec.~\ref{sec:statistical_analysis}, Table~\ref{tab:stat_tests}), while the CM-ATC errors increased instead (\(p = 0.012\)). For CBPE and CM-DoC, all calibration techniques led to lower errors (lower overall MAEs in column~\textbf{d} compared to column~\textbf{a}), except for the NPV of CBPE with TS and IR, with the most drastic and consistent error reduction achieved by our proposed BCSTS calibration.
Combining CBPE or CM-DoC with subgroup-specific BCSTS allowed us to estimate all performance metrics with low error, as indicated by the pink bars in column~\textbf{d}.
Pooling the errors across PPV, NPV, accuracy, and balanced accuracy, we achieved an MAE of $0.009 \pm 0.002$ (\(\pm\) bootstrap standard error), compared with \(0.086 \pm 0.003\) with the best global calibration (column~\textbf{a}). With errors below one percentage point across the full shift range, these estimates are accurate enough to be useful for post-deployment monitoring, provided subgroup membership is available as metadata.

The multi-class acquisition experiments showed a similar benefit from subgroup calibration (Fig.~\ref{fig:multiclass_acquisition_shift}, columns~\textbf{d--e}; \(p < 0.01\) for CBPE and CM-DoC with subgroup CM-TS). For PPV, BCSTS and CM-TS performed equally well as subgroup calibrators: combined with CBPE or CM-DoC, they estimated aggregated PPV with an MAE of $0.010 \pm 0.004$ to $0.012 \pm 0.005$ and mild-DR PPV with $0.017 \pm 0.006$, about six times lower than with the best standard calibration. For mild-DR recall, CM-TS roughly halved the error compared with BCSTS. Unlike PPV, recall depends on the off-diagonal confusion-matrix entries, which CM-TS calibrates explicitly but BCSTS does not. The same pattern held across all classes, with the largest difference for referable DR (Appendix~\ref{app:full_multiclass_metrics}). CM-ATC could not keep up with the other two estimators: with every calibrator, subgroup calibration changed its errors averaged over the PPV or recall metrics only slightly or increased them, and they remained above those of CBPE and CM-DoC combined with BCSTS or CM-TS.

\paragraph{Prevalence shift.}
In the binary setting under prevalence shift (Fig.~\ref{fig:binary_prevalence_shift}, columns~\textbf{d}--\textbf{e}), shift mitigation through prior correction again led to substantially better performance estimates for all estimators (\(p < 0.01\) for each with BCSTS), but most markedly for CBPE and CM-DoC. Combining CBPE or CM-DoC with prior correction and BCSTS yielded the lowest estimation errors, as indicated by the pink bars in column~\textbf{d}. Averaged over PPV, NPV, accuracy, and balanced accuracy, BCSTS achieved an MAE of $0.010 \pm 0.001$ for both estimators. Their best combinations with standard calibration yielded substantially higher errors: $0.092 \pm 0.001$ for CBPE and $0.095 \pm 0.001$ for CM-DoC.
Prior correction also moderately improved CM-ATC, but the improvement was less pronounced and less consistent across metrics.

The multi-class prevalence experiments likewise benefited from prior correction (Fig.~\ref{fig:multiclass_prevalence_shift}, columns~\textbf{d--e}; \(p < 0.01\) for CBPE and CM-DoC with CM-TS). When calibrating with CM-TS before prior correction, CBPE and CM-DoC estimated all four shown metrics with an MAE between $0.012 \pm 0.005$ and $0.017 \pm 0.008$, reducing the PPV errors at least fivefold compared with the best standard calibration. BCSTS performed similarly for aggregated PPV and macro recall, but left clearly larger errors for the class-specific mild-DR metrics. CM-ATC showed mixed effects, and its averaged error did not change significantly ($0.122$ with the best standard calibration, $0.107$ with CM-TS and prior correction; \(p = 0.10\)).

\subsection{Low aggregate error can mask class-wise errors}
\label{sec:aggregate_hide_class_wise_errors}
Not every mitigated estimator--calibrator pair recovered the realized performance metrics in Figs.~\ref{fig:binary_shift_failure_modes} and~\ref{fig:multiclass_shift}, and low error in an aggregate metric does not guarantee that the underlying confusion matrix has been recovered. Under binary acquisition shift, CBPE combined with subgroup TS or subgroup IR achieved low errors for accuracy and balanced accuracy (Fig.~\ref{fig:binary_acquisition_shift}, column~\textbf{d}, bottom two rows), whereas the corresponding PPV and NPV errors remained considerably larger (top two rows). The CBPE predictions (blue markers in column~\textbf{e}), for example, overestimated PPV and underestimated NPV over much of the shift range. %
The multi-class experiments showed the same pattern. Under
acquisition shift (Fig.~\ref{fig:multiclass_acquisition_shift}, column~\textbf{d}),
several estimator--calibrator pairs achieved low errors for the aggregated
metrics while their class-specific errors remained considerably larger. For instance, CM-DoC with subgroup BCSTS estimated macro recall slightly better
than with subgroup CM-TS, although its mild-DR recall error was more than twice
as large. Because
micro- and macro-averaging pool over classes, opposing class-specific errors can
cancel, so that a low aggregate error does not imply an accurately estimated
confusion matrix. Judging the estimator–calibrator pairs by aggregate metrics alone would therefore not reveal which combinations estimate each class accurately and which merely benefit from opposing class-specific errors cancelling out.

\begin{figure}
    \centering
    \includegraphics[width=0.95\linewidth]{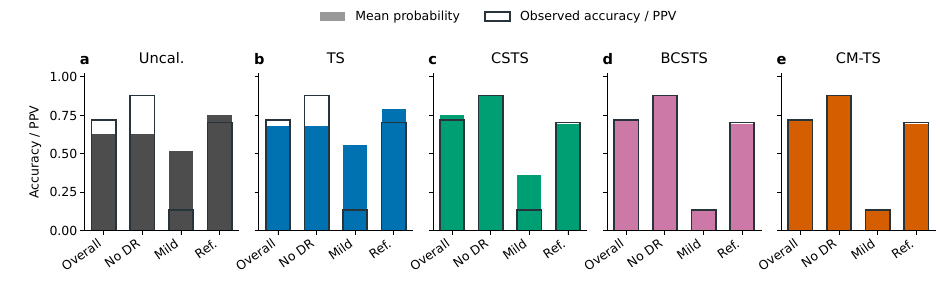}
    \caption{Class-specific agreement on in-distribution EyePACS test data. Panels compare uncalibrated scores, TS, CSTS, BCSTS, and CM-TS. Filled bars show average confidences; outlines show observed accuracy or class-specific PPV. The accuracy group uses the average confidence of the original predicted class across all examples; the remaining groups condition on predictions of no DR, mild DR, or referable DR. All quantities are evaluated on held-out data, with model predictions fixed across calibrators.}
    \label{fig:compact_classwise_calibration}
\end{figure}

\subsection{Effective shift mitigation alone does not guarantee accurate performance estimation}
\label{sec:calibrator_diagnostics}
All estimators in Figs.~\ref{fig:binary_shift_failure_modes} and~\ref{fig:multiclass_shift} used the same shift-aware mitigation for acquisition and prevalence shift, respectively, yet their estimation errors differed substantially, especially across calibration methods, and some combinations recovered aggregate metrics while leaving large class-specific errors. We therefore examine calibration in more detail in the prevalence shift multi-class setting to understand why some calibrators support more accurate performance estimation than others and under which conditions shift-aware mitigation succeeds. The corresponding analysis for acquisition shift, with subgroup calibration as the mitigation, is shown in Appendix~\ref{app:calibrator_diagnostics}, and the calibration errors across all shifts are reported in Appendix~\ref{app:calibration_under_shift}. 

Figure~\ref{fig:compact_classwise_calibration} illustrates which quantities the selected calibration techniques target and how closely they match them. It compares the average confidence in the predicted class with the observed fraction of correct predictions, both overall and within each predicted-class group. These observed fractions are the accuracy and the class-specific positive predictive value (PPV), respectively. For confidence-based estimators to give reliable estimates of these metrics, the average confidence in each group must either match the observed frequency (i.e., the model is well calibrated) or the estimator must correct for the mismatch.

Without calibration, the mean predicted-class probability underestimated overall accuracy (Fig.~\ref{fig:compact_classwise_calibration}, panel~\textbf{a}), with larger discrepancies within the predicted-class groups. TS fits a single temperature, which reduced the overall gap but left the class-specific discrepancies largely unchanged (panel~\textbf{b}). CSTS fits a separate temperature for each predicted-class group and thereby closed most of these discrepancies (panel~\textbf{c}). However, a positive temperature preserves the ordering of the logits. Since the predicted class maximizes the predictive distribution over $K$ classes, its probability is necessarily at least $1/K$. 
For mild DR, CSTS therefore remained overconfident relative to the observed PPV. BCSTS adds output-class biases which allowed it to match the mild-DR PPV closely (panel~\textbf{d}). CM-TS matched these quantities equally well (panel~\textbf{e}). It goes further, however: it fits the full conditional class distribution within each predicted-class group rather than only its diagonal entry. %

\begin{figure}
    \centering
    \includegraphics[width=0.95\linewidth]{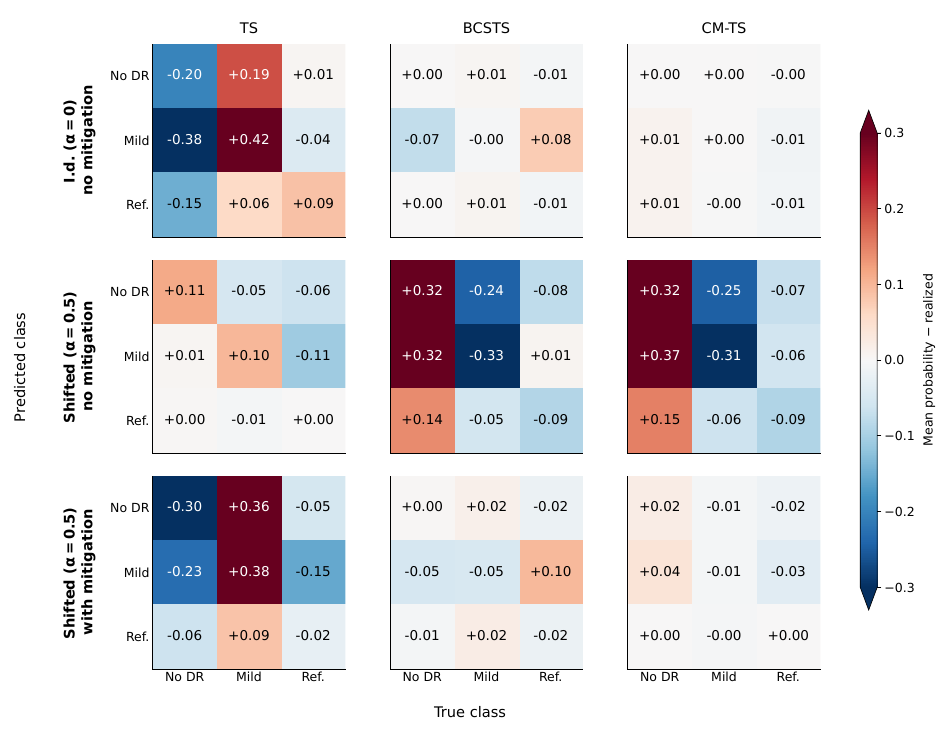}
    \caption{Difference between average calibrated confidence and observed class frequencies for each pair of predicted and true class, for TS, BCSTS, and CM-TS on EyePACS. Rows of panels show in-distribution data (\(\alpha=0\), top), prevalence-shifted data without prior correction (\(\alpha=0.5\), middle), and the same shifted data with prior correction (bottom). Within each matrix, rows denote the original predicted class and columns the true class. Each cell shows the mean calibrated probability minus the observed conditional frequency, also encoded by colour; positive values indicate that the calibrated probability exceeds the observed frequency.}
    \label{fig:compact_matrix_calibration}
\end{figure}

Figure~\ref{fig:compact_matrix_calibration} shows the effect of this additional constraint on the whole confusion matrix. In-distribution (top row), BCSTS and CM-TS agreed comparably well on the diagonal, but only CM-TS also matched the off-diagonal entries, reducing the calibration gap. Under prevalence shift, the agreement deteriorated for BCSTS and CM-TS, while it improved for TS (middle row). Shift mitigation through prior correction (bottom row) restored the agreement for BCSTS and, most closely, for CM-TS. Because prior correction reweights and renormalizes the full probability vector, its success depends on how well that vector is calibrated, and errors in the off-diagonal probabilities carry over into the corrected scores. TS illustrates this: its apparent agreement under shift without correction was likely coincidental, and prior correction amplified its in-distribution miscalibration instead of removing it. BCSTS retained visible off-diagonal errors after correction, for example, for mild-DR predictions, whereas CM-TS matched the full matrix closely. Recall that the positive predictive value (PPV) is the proportion of predicted positives that are truly positive: PPV estimators therefore only depend on the diagonal of the confusion matrix. The low calibration error of both BCSTS and CM-TS in Fig.~\ref{fig:compact_matrix_calibration} explains why both calibrators yielded similar PPV estimates without correction, whereas the off-diagonal errors of BCSTS led to larger recall estimator errors (which depend on the off-diagonal) and to less precise estimates after prior correction. Accordingly, across the multi-class experiments, CM-TS combined with CBPE or CM-DoC yielded the lowest error averaged over the aggregated and class-specific metrics in three of the four settings (Fig.~\ref{fig:multiclass_shift}, column~\textbf{d}; all classes in Appendix~\ref{app:per_metric_mae}). The only exception was PPV under acquisition shift, which depends only on the diagonal entries and involves no prior correction; here, BCSTS was marginally better.

\subsection{Prevalence correction remains effective with estimated target priors}
\label{sec:results_em}
\begin{figure}
    \centering
    \begin{subfigure}[t]{\textwidth}
        \centering
        \includegraphics[width=0.7\linewidth]{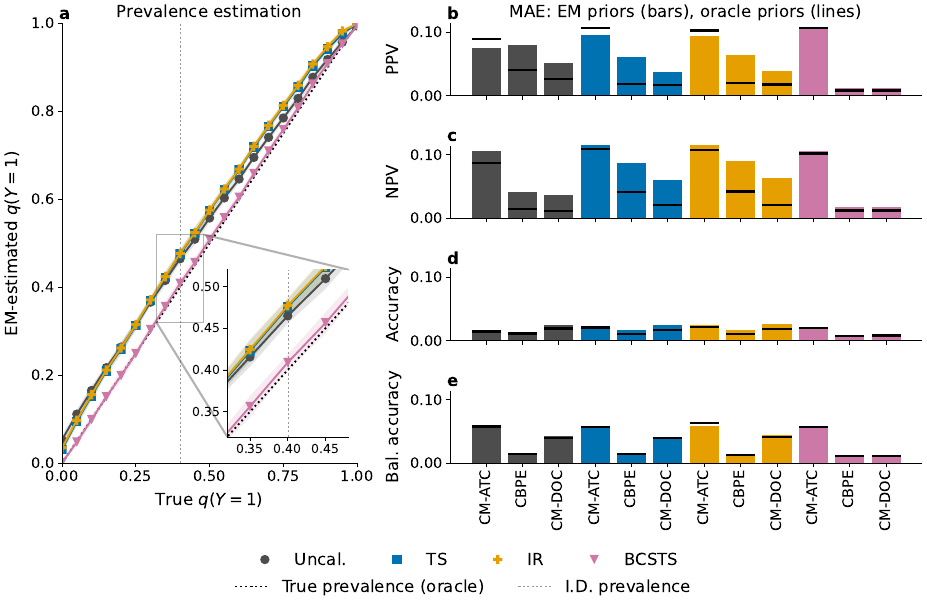}
        \caption{Binary prevalence shift.}
        \label{fig:binary_em}
    \end{subfigure}
    \hfill
    \begin{subfigure}[t]{\textwidth}
        \centering
        \includegraphics[width=0.7\linewidth]{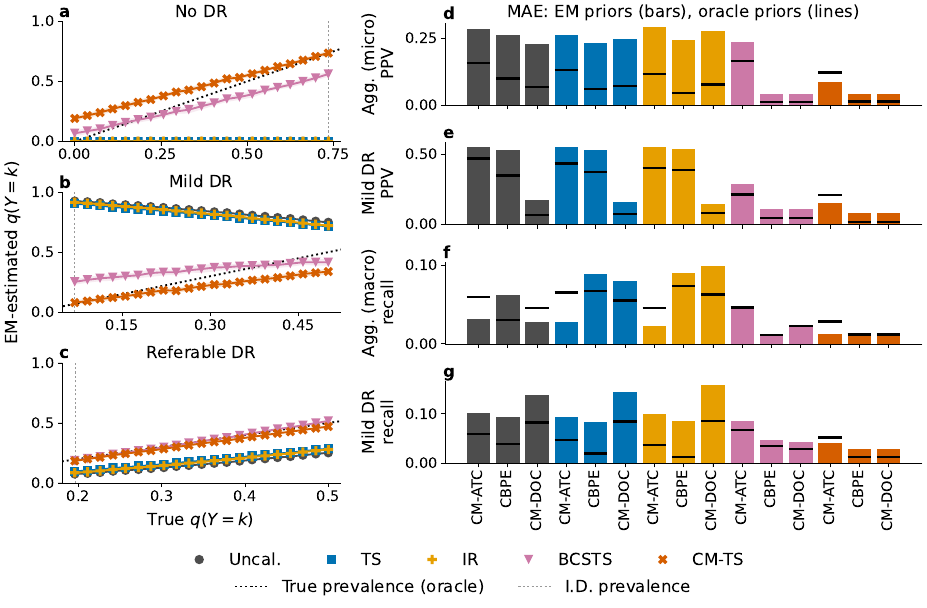}
        \caption{Multi-class prevalence shift.}
        \label{fig:multiclass_em}
    \end{subfigure}
    \caption{Prevalence correction using EM-estimated versus oracle target priors. \textbf{(A)}~Binary setting (PPV, NPV, accuracy, balanced accuracy). \textbf{(B)}~Multi-class setting (aggregated and mild-DR PPV and recall). Bars show the MAE with EM-estimated priors, black horizontal lines show the corresponding MAE with oracle priors. Bar colours identify calibration methods. Curve panels show EM-estimated versus true target prevalence. Black dotted lines indicate the realized class prevalences and vertical grey dotted lines the in-distribution prevalences.}
    \label{fig:em}
\end{figure}

The experiments with prevalence shift so far assumed that the target class prevalences were known. As a proof of concept that performance estimation under prevalence shift can also work reliably without this oracle knowledge, we replaced the oracle priors with class priors estimated by expectation maximization (EM) in a procedure proposed by~\citet{Saerens2002Adjusting}. Replacing oracle priors with EM-estimated priors retained most of the benefit of mitigation for the best estimator--calibrator pairs (Fig.~\ref{fig:em}; \(p < 0.01\) against the best standard calibration for CBPE and CM-DoC in both settings). This removes reliance on domain or oracle knowledge about target priors.
In the binary setting, EM with BCSTS recovered the true prevalence almost exactly: its curve (pink) lies close to the ground truth (black dotted line) across the full shift range, whereas the other calibrators consistently overestimated the positive-class prevalence (Fig.~\ref{fig:binary_em}, panel~\textbf{a}). 
This behaviour translates to the performance estimator errors obtained with EM-estimated priors (coloured bars in panels~\textbf{b--e}) compared with oracle priors (black horizontal lines). With BCSTS calibration (pink bars), the CBPE and CM-DoC estimators matched all realized performance metrics closely (error of 1.2 percentage points averaged over the four metrics, compared with 9.2 and 9.5 without prior correction; \(p < 0.01\)), and matched the estimates obtained with oracle prior knowledge. In contrast, EM-estimated prevalence shift led to increased performance estimation errors for the other calibration techniques as well as the uncalibrated scores.

In the multi-class setting, the class prevalences were recovered less precisely (Fig.~\ref{fig:multiclass_em}, panels~\textbf{a--c}). EM-based prevalence estimation failed on uncalibrated scores as well as on TS and IR calibration, where mild DR was severely overestimated across the shift range. This also led to large performance estimation errors for all metrics (coloured bars in panels~\textbf{d--g}). BCSTS and CM-TS recovered the referable-DR prevalence closely (panel~\textbf{c}), but misestimated the no-DR and mild-DR prevalences in different parts of the shift range: CM-TS was accurate near the in-distribution setting and deteriorated under strong shift, whereas BCSTS showed the opposite pattern (panels~\textbf{a,\,b}). The misestimated priors propagated directly into the performance estimates (panels~\textbf{d--g}): where EM failed, the estimation errors generally increased for all metrics. 
Only CBPE and CM-DoC combined with BCSTS or CM-TS remained competitive. 
Nevertheless, even with estimated priors, the combination of BCSTS or CM-TS with CBPE or CM-DoC remained competitive, with estimated performance matching realized performance with an error of 4.7 percentage points with CM-TS (averaged over all eight PPV and recall metrics). This error remained significantly lower than without prior correction under the best standard calibration (10.0 and 13.4 percentage points for CBPE and CM-DoC; \(p < 0.01\)).

\section{Discussion}
\label{sec:discussion}

\paragraph{From predicting accuracy to the confusion matrix.}
In this work, we investigated whether clinically relevant performance metrics can be estimated from unlabelled deployment data under distribution shift using confidence-based estimators. We extended established confidence-based accuracy estimators to predict the binary confusion matrix and generalized them to multi-class classification. The binary case is relatively simple: a wrong positive prediction can only be a false positive, so PPV and NPV determine all four entries. With more than two classes, an estimator must also decide how the errors of each predicted class are distributed over the remaining classes. The multi-class versions of CBPE, CM-DoC, and CM-ATC do this by estimating every conditional frequency \(P(Y=j\mid\hat{Y}=i)\), from which any confusion-matrix-based metric follows. This also has implications for the calibration requirements. For accuracy estimation, it is enough that the mean confidence matches the overall accuracy. For confusion-matrix estimation, the mean probability assigned to class \(j\) among the samples predicted as class \(i\) has to match the corresponding conditional frequency. We introduced calibrators that fit these quantities directly. BCSTS adds class biases to class-specific temperature scaling~\citep{li2022estimating}, which allows it to match low predictive values; CM-TS additionally fits the off-diagonal entries. These calibrators optimize the signal that the estimators depend on, and for exactly matched targets CM-DoC and CBPE yield the same confusion matrix (Sec.~\ref{sec:relation_cmdoc}).

\paragraph{Without shift-aware mitigations, estimates are biased under distribution shift.}
Under distribution shift, none of the performance estimators remained reliable, whichever calibrator they were paired with. Under both prevalence and acquisition shift, and in both the binary and the multi-class task, the estimates deteriorated under stronger shifts, and standard post-hoc calibration did not remove this bias (Sec.~\ref{sec:results_failure}). 
The reason is that every confidence-based estimator relies on a relationship between confidence and correctness that is learned on validation data. Calibrators fitted on the validation set, including the ones we propose, encode the validation class priors (for prevalence shift) and the validation subgroup mixture (for acquisition shifts). When either changes, the learned relationship may no longer hold on the deployment population, in line with previous findings that calibration does not transfer under shift~\citep{Roschewitz2025Where,Godau2025Navigating}. %
Shift-aware mitigation restored reliable estimates. With prior correction under prevalence shift and subgroup calibration under acquisition shift, CBPE and CM-DoC estimated the realized metrics accurately over the full shift range, whereas their best combinations with only global calibration deviated substantially (Sec.~\ref{sec:results_mitigation}). 

\paragraph{Choice of calibrator.}
Global calibrators such as temperature scaling and isotonic regression can support accurate accuracy estimates, but they leave opposing class-specific errors that cancel only in the aggregated metrics (Sec.~\ref{sec:aggregate_hide_class_wise_errors}). For confusion-matrix estimation, the calibrator should instead match the label distribution within each predicted class. CM-TS does this for the full matrix, which has two benefits. It makes metrics that depend on off-diagonal entries, such as multi-class recall, accessible to estimation. And because prior correction, as well as EM-based prior estimation~\citep{Saerens2002Adjusting}, reweights the full probability vector, it provides the necessary calibrated posteriors. We therefore recommend CM-TS for multi-class confusion-matrix estimation; in the binary setting, where the diagonal entries determine the full matrix, BCSTS is sufficient.

\paragraph{Practical recommendations.}
Taken together, our results suggest a practical recipe. For confusion-matrix estimation and the metrics derived from it, confidence-based estimators that use the score magnitudes (CBPE and CM-DoC), combined with calibrators that fit the class-conditional label distributions (BCSTS in the binary task, CM-TS in the multi-class task), performed best. Under distribution shift, however, the relationship between scores and outcomes learned on validation data can break, and the estimates should then not be trusted, irrespective of the calibrator. If the shift type is known, shift-aware correction such as prior correction or subgroup calibration can recover performance estimates that are close to the realized performance.

\paragraph{Limitations.}
Using prior correction and subgroup calibration to recover reliable performance estimates depends on information that we assumed to be available. First, we assumed that the type of shift is known and that only one shift is present. Second, prevalence correction requires the target priors. We showed that EM can estimate them, and other quantification methods exist~\citep{Lipton2018Detecting,Alexandari2020Maximum,González2024Binary}, but any error in the estimated priors translates into error in the performance estimates. Third, we modelled acquisition shift as a change in the proportions of subgroups of the population. Subgroup calibration relies on overlap: it cannot correct for acquisition conditions that were not present in the validation split, such as entirely new scanners. Fourth, we assumed that subgroup membership is known for validation and deployment samples. In clinical practice, such information is sometimes available as metadata, for example, the imaging site or scanner type, but shifts can also occur along unrecorded axes~\citep{Koch2022Hidden}. In that case, the relevant subgroups would have to be recovered with subgroup-discovery methods~\citep{bissoto2025subgroup,Eyuboglu2022Domino,oakden2020hidden}, and errors in the discovered groups would affect the calibration. The bootstrap standard errors and tests capture the variability due to the finite test split, but not the variability due to model training or the choice of the calibration split, since all results are based on a single model and one validation split per dataset. The EyePACS data were split at the image level, so images of the same patient may appear in both validation and test data, which could make the in-distribution estimates slightly optimistic. Finally, both shifts were simulated by resampling, the acquisition shift was induced with synthetic artefacts: how well the findings carry over to naturally occurring shifts remains to be shown.

\paragraph{Summary and future work.}
We developed a framework for label-free performance monitoring that relies on three critical components: an estimator of the full confusion matrix, a calibrator matched to the performance metrics of interest, and a distribution shift mitigation strategy. With these ingredients, we achieved accurate and robust performance estimates on binary chest radiograph and multi-class retinal fundus image classification tasks under distribution shifts.
An important open question remains: which shift, if any, is present in the deployment data. 
Establishing which shift is present in the deployment data without oracle knowledge, and handling prevalence and acquisition shift jointly, are the main steps that remain before such estimators can support post-market surveillance in practice.

\newpage
\clearpage
\appendix
\counterwithin*{figure}{section}\counterwithin*{table}{section}\counterwithin*{equation}{section}
\renewcommand{\thefigure}{\thesection.\arabic{figure}}
\renewcommand{\thetable}{\thesection.\arabic{table}}
\renewcommand{\theequation}{\thesection.\arabic{equation}}
\section{Model training and calibration details}
\label{app:training}

\paragraph{Models.}
We trained four classifiers: one on CheXpert Plus and one on its artefact-augmented variant (binary), and one on EyePACS and one on its artefact-augmented variant (three classes). All four used a ResNet-50 backbone initialized with ImageNet weights (torchvision \texttt{IMAGENET1K\_V2}). The final fully connected layer was replaced by a linear classification head with the corresponding number of outputs. The full network was fine-tuned, with no frozen layers.

\paragraph{Preprocessing and augmentation.}
All images were converted to RGB and preprocessed with the standard ImageNet pipeline of the pretrained weights: resizing to \(232\) pixels on the shorter side, centre cropping to \(224\times224\) pixels, and normalization with the ImageNet channel mean and standard deviation. During training, the CheXpert Plus model used random horizontal flips and random rotations of up to \(\pm10^{\circ}\). The EyePACS model additionally used colour jitter (brightness, contrast, and saturation, strength \(0.1\)). For the artefact-augmented EyePACS model, all augmentations were disabled. Flips and rotations would move the class-specific patch to another class's location, and colour jitter would alter the patch colour. In the artefact-augmented EyePACS images, the patch was drawn on the original-resolution image (side length \(640\) pixels) before resizing.

\paragraph{Optimization.}
All models were trained with AdamW (\(\beta_1=0.9\), \(\beta_2=0.999\), weight decay \(10^{-4}\)) and a class-weighted cross-entropy loss. The class weights were set proportional to the inverse class frequencies in the training split and normalized to have mean one, which counteracts the class imbalance, particularly the under-represented mild DR class in EyePACS. No learning-rate schedule was used. For the CheXpert Plus models, we evaluated balanced accuracy on the validation split after every epoch and kept the checkpoint with the highest value; training stopped early if validation balanced accuracy did not improve for a fixed number of epochs. For the EyePACS models, checkpoint selection used a separate selection split instead: from the EyePACS training split, we held out \(2{,}634\) images (\(7.5\%\) of the dataset, sampled per image and stratified by the five-level grade), leaving \(21{,}954\) images for training. After every epoch, we evaluated the class-weighted cross-entropy loss on this selection split, kept the checkpoint with the lowest value, and stopped early if it did not improve for a fixed number of epochs. The EyePACS validation split was therefore used exclusively for fitting the calibrators and performance estimators, so that model selection did not bias the validation confusion matrices from which they were fitted. The remaining hyperparameters are listed in Table~\ref{tab:training_hparams}. All experiments used random seed \(42\).

\begin{table}[pos=h]
\centering
\caption{Training hyperparameters.}
\label{tab:training_hparams}
\begin{tabular}{lcc}
\toprule
 & CheXpert Plus (both variants) & EyePACS (both variants) \\
\midrule
Batch size & 32 & 64 \\
Learning rate & \(10^{-3}\) & \(10^{-4}\) \\
Maximum epochs & 100 & 80 \\
Early-stopping patience (epochs) & 20 & 10 \\
Model-selection criterion & validation balanced accuracy & selection-split loss \\
\bottomrule
\end{tabular}
\end{table}

\paragraph{Calibration.}
All post-hoc calibrators were fitted on the logits of the validation split while the network weights stayed fixed. The subgroup-aware variants were fitted separately on each validation subgroup. Temperatures were parameterized in log space to keep them positive. All parameters were optimized with Adam (learning rate \(0.01\)) for at most \(800\) iterations, and the parameters with the lowest objective were kept. The class-specific methods (CSTS, BCSTS, CM-TS) minimized the mean absolute difference between the mean calibrated probabilities within each predicted-class group and the corresponding empirical targets on the validation set. For CSTS and BCSTS, the targets were the class-wise PPVs. For CM-TS, the targets were the full conditional label distributions \(P(Y=j\mid\hat{Y}=c)\). Predicted-class groups with no validation samples were excluded from the objective. The log-temperatures and biases were regularized with an \(\ell_2\) penalty of strength \(10^{-3}\), and the biases were centred within each row to remove the softmax's invariance to a common shift.

\section{Calibration under Shift}
\label{app:calibration_under_shift}

\subsection{Calibration metrics}
\label{app:calibration_metrics}
Calibration is quantified by the expected calibration error (ECE) and the root Brier score (RBS) of the scores \(\tilde{\mathbf{p}}_n\) passed to the estimators, computed on each resampled test set of size \(N\) and averaged over the resamples.

\paragraph{ECE.}
For the samples with predicted class \(\hat{y}_n=i\), we partition the scores \(\tilde{p}_{n,i}\) into \(B=15\) equal-frequency bins \(\mathcal{B}_{i,1},\dots,\mathcal{B}_{i,B}\) and compute
\begin{equation*}
    \mathrm{ECE}_i
    =
    \sum_{b=1}^{B} \frac{|\mathcal{B}_{i,b}|}{\hat{N}_i}
    \left|
        \frac{1}{|\mathcal{B}_{i,b}|}\sum_{n\in\mathcal{B}_{i,b}} \left(\ind\{y_n=i\} - \tilde{p}_{n,i}\right)
    \right|,
\end{equation*}
where \(\hat{N}_i\) is the number of samples predicted as class \(i\). In the multi-class setting, we report the macro average \(\frac{1}{K}\sum_{i=1}^{K}\mathrm{ECE}_i\). In the binary setting, the ECE is computed in the same way over all samples, using the positive-class score \(\tilde{p}_{n,1}\) and the label \(y_n\).

\paragraph{RBS.}
\begin{equation*}
    \mathrm{RBS}
    =
    \sqrt{\frac{1}{N}\sum_{n=1}^{N}\sum_{j=1}^{K}\left(\tilde{p}_{n,j}-\ind\{y_n=j\}\right)^2},
\end{equation*}
where in the binary setting only the positive class is included in the inner sum.

\subsection{Calibration under shift}
\label{app:calibration_under_shift_results}
\begin{figure}[pos=!h]
    \centering
    \includegraphics[width=0.9\linewidth]{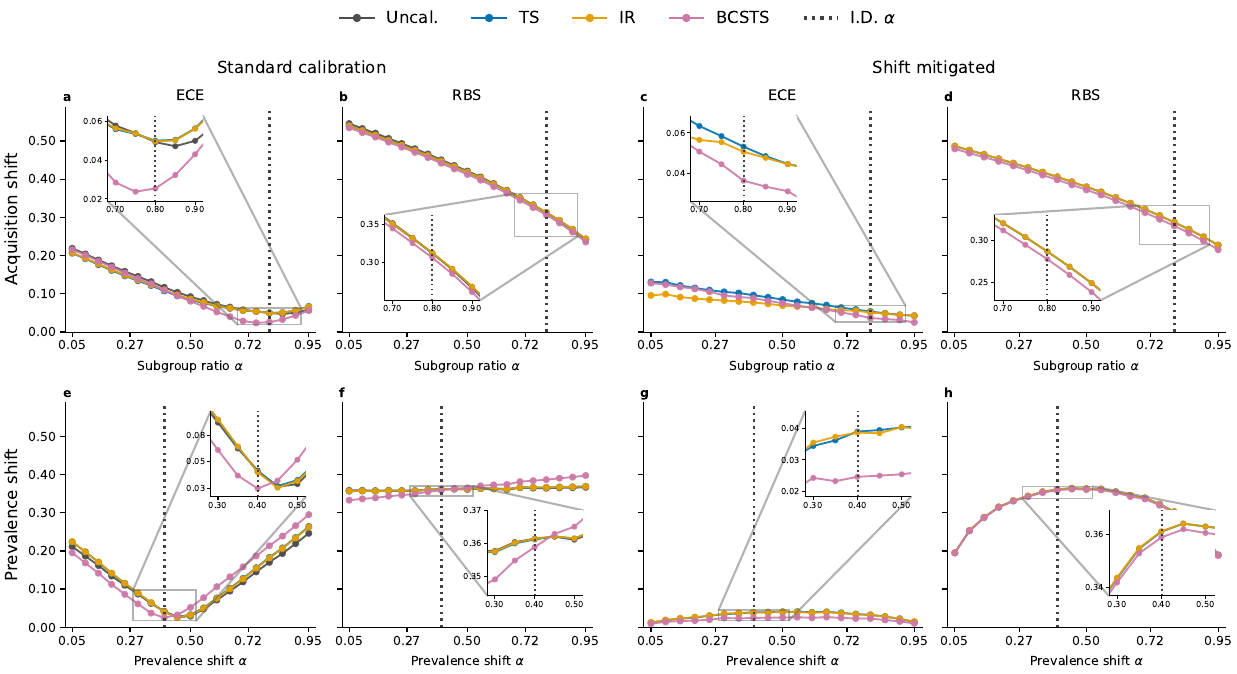}
    \caption{Binary calibration diagnostics on CheXpert Plus under acquisition shift (top row, panels~\textbf{a--d}) and prevalence shift (bottom row, panels~\textbf{e--h}). The left two columns show expected calibration error (ECE) and root Brier score (RBS) with standard post-hoc calibration (\textbf{a}, \textbf{b}, \textbf{e}, \textbf{f}); the right two columns show the same metrics after shift-aware correction (\textbf{c}, \textbf{d}, \textbf{g}, \textbf{h}), i.e., subgroup calibration for acquisition shift and prior correction for prevalence shift. The vertical dotted lines mark the in-distribution settings, \(\alpha=0.8\) and \(\alpha\approx0.4\), respectively; insets magnify the region around them.}
    \label{fig:binary_calibration_error}
\end{figure}

\begin{figure}[pos=!h]
    \centering
    \includegraphics[width=0.9\linewidth]{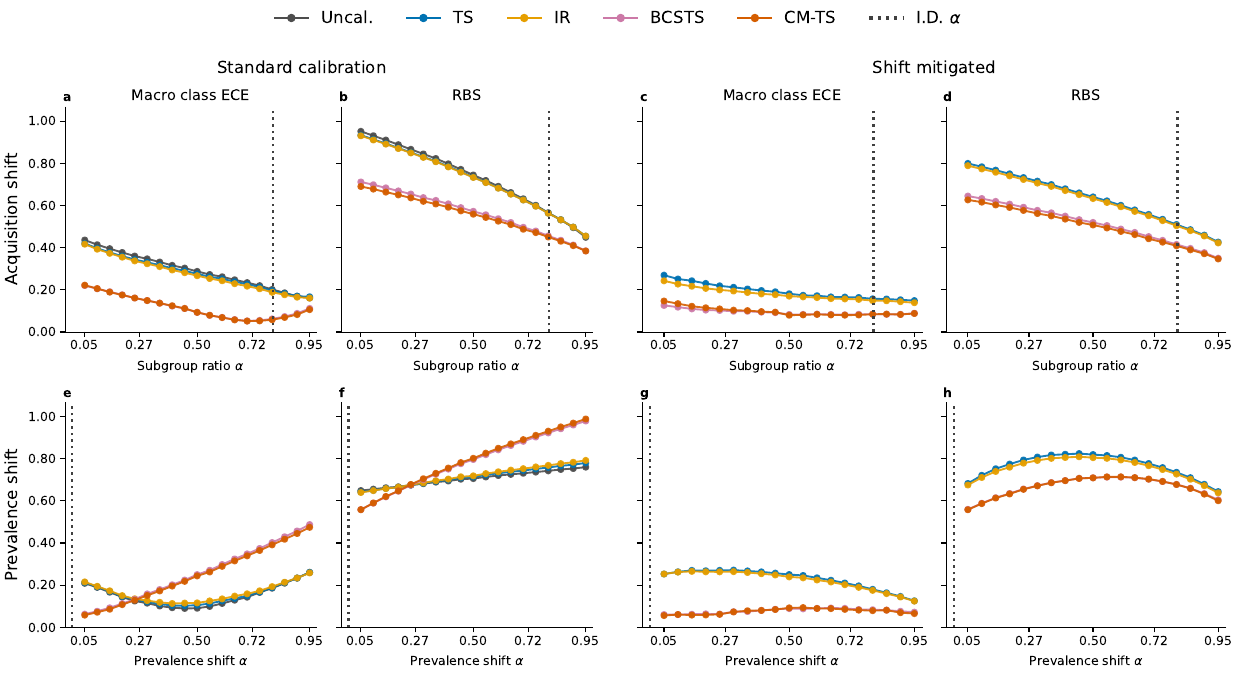}
    \caption{Multi-class calibration error on EyePACS under acquisition shift (top row, panels~\textbf{a--d}) and prevalence shift (bottom row, panels~\textbf{e--h}). The left two columns show the macro class ECE and the RBS with standard post-hoc calibration (\textbf{a}, \textbf{b}, \textbf{e}, \textbf{f}); the right two columns show the same metrics after shift-aware correction (\textbf{c}, \textbf{d}, \textbf{g}, \textbf{h}), i.e., subgroup calibration for acquisition shift and prior correction for prevalence shift. The vertical black dotted line indicates the in-distribution setting, \(\alpha=0.8\) for acquisition shift and \(\alpha=0\) for prevalence shift.}
    \label{fig:multiclass_calibration_error}
\end{figure}

Figures~\ref{fig:binary_calibration_error} and~\ref{fig:multiclass_calibration_error} show the ECE and RBS of the scores passed to the estimators across the shift range, with standard post-hoc calibration (left two columns) and with shift-aware mitigation (right two columns). Near the in-distribution setting, only the class-specific calibrators clearly lowered the ECE, while TS and IR stayed close to the uncalibrated scores throughout. Except under multi-class acquisition shift, this advantage disappeared with increasing shift: the ECE of the class-specific calibrators increased and, at the strongest shifts, reached or exceeded that of the uncalibrated scores.

\paragraph{Binary classification.}
Figure~\ref{fig:binary_calibration_error} shows ECE and RBS on CheXpert Plus. Under acquisition shift, the ECE of all calibrators increased as the subgroup ratio moved away from the in-distribution setting; BCSTS lowered the ECE mainly near the in-distribution setting (panel~\textbf{a}, inset). Subgroup calibration reduced the ECE of all calibrators at low subgroup ratios (panel~\textbf{c}). Under prevalence shift, the ECE increased towards both ends of the prevalence range for all calibrators, most strongly for BCSTS at high prevalence (panel~\textbf{e}). With prior correction, the ECE of all calibrators remained below \(0.05\) across the full range (panel~\textbf{g}).

\paragraph{Multi-class classification.}
Figure~\ref{fig:multiclass_calibration_error} shows the macro class ECE and RBS on EyePACS. Under acquisition shift, the macro class ECE of all calibrators increased towards low \(\alpha\) (panel~\textbf{a}). BCSTS and CM-TS lowered the ECE substantially compared with the uncalibrated scores, TS, and IR across the full range, but did not prevent this increase. Subgroup calibration reduced the ECE of all calibrators at low \(\alpha\), and BCSTS and CM-TS again reached the lowest ECE and RBS (panels~\textbf{c}, \textbf{d}). Under prevalence shift, BCSTS and CM-TS were the best calibrated close to the in-distribution class distribution, but their ECE and RBS grew strongly with the shift (panels~\textbf{e}, \textbf{f}). With prior correction, the ECE of BCSTS and CM-TS stayed below \(0.1\) across the full range, whereas that of TS and IR was lower than with standard calibration only at the strongest shifts (panel~\textbf{g}).


\clearpage
\newpage

\section{Calibration analysis under acquisition shift}
\label{app:calibrator_diagnostics}
\begin{figure}[pos=h]
    \centering
    \includegraphics[width=0.95\linewidth]{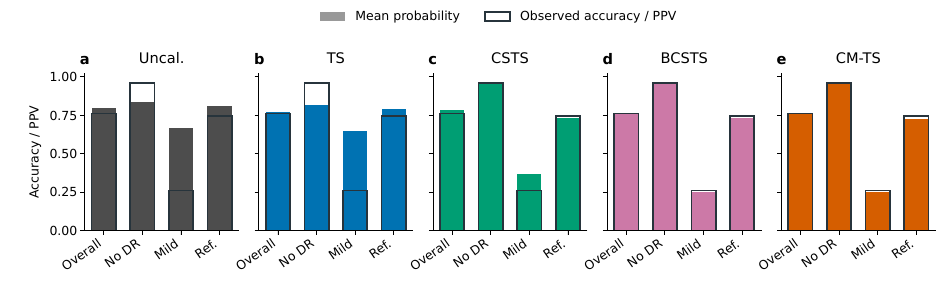}
    \caption{Class-specific agreement on in-distribution test data (\(\alpha=0.8\)) of the multi-class acquisition-shift experiment on EyePACS. Panels compare uncalibrated scores, TS, CSTS, BCSTS, and CM-TS; filled bars show mean probabilities and outlines show observed accuracy or class-specific PPV. Model predictions remain fixed across calibrators.}
    \label{fig:multiclass_acquisition_classwise}
\end{figure}

\begin{figure}[pos=hp]
    \centering
    \includegraphics[width=0.95\linewidth]{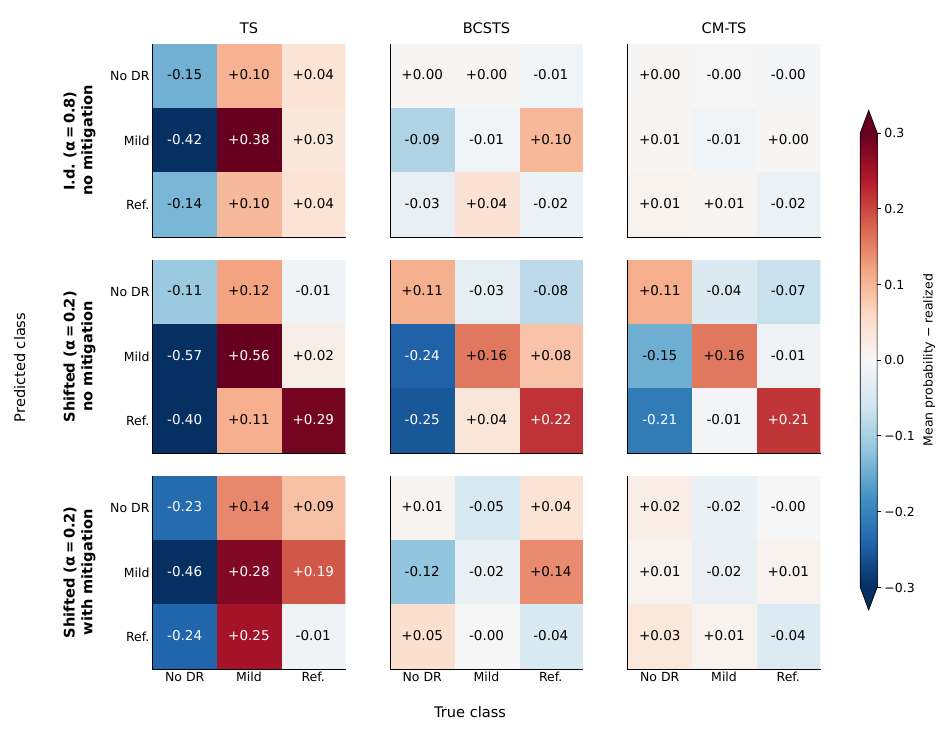}
    \caption{Difference between average calibrated confidence and observed class frequencies for each pair of predicted and true class, for TS, BCSTS, and CM-TS under multi-class acquisition shift on EyePACS. Rows of panels show in-distribution data (\(\alpha=0.8\), top), shifted data (\(\alpha=0.2\)) with standard calibration (middle), and the same shifted data with subgroup calibration (bottom). Within each matrix, rows denote the original predicted class and columns the true class. Each cell shows the mean calibrated probability minus the observed conditional frequency, also encoded by colour; positive values indicate that the calibrated probability exceeds the observed frequency. Model predictions remain fixed across calibrators.}
    \label{fig:multiclass_acquisition_class_pair}
\end{figure}

Figures~\ref{fig:multiclass_acquisition_classwise} and~\ref{fig:multiclass_acquisition_class_pair} repeat the analysis of Sec.~\ref{sec:calibrator_diagnostics} (Figs.~\ref{fig:compact_classwise_calibration} and~\ref{fig:compact_matrix_calibration}) for the multi-class acquisition shift, with subgroup calibration as the mitigation. In distribution, the calibrators showed the same progression as under prevalence shift (Fig.~\ref{fig:multiclass_acquisition_classwise}): uncalibrated scores and TS strongly overestimated the mild-DR PPV, CSTS reduced but did not remove this gap, and BCSTS and CM-TS matched all class-specific PPVs closely.

The class-pair matrices (Fig.~\ref{fig:multiclass_acquisition_class_pair}) again separated BCSTS from CM-TS. In distribution (top row), BCSTS misallocated the off-diagonal probability among images predicted as mild DR, whereas CM-TS matched all class pairs. Under the shift, standard calibration failed for all three calibrators (middle row). With subgroup calibration (bottom row), BCSTS recovered the diagonal entries but retained its off-diagonal misallocation, whereas CM-TS matched all class pairs closely. PPV estimates depend only on the diagonal entries, which BCSTS recovers, and unlike prior correction, subgroup calibration does not reweight and renormalize the probability vector, so the off-diagonal errors do not propagate into the diagonal. They therefore leave the PPV estimates unaffected but affect recall: they make the estimated mild-DR column too small and the referable-DR column too large, which explains the overestimated mild-DR recall and the underestimated referable-DR recall of BCSTS (Appendix~\ref{app:full_multiclass_metrics}, Fig.~\ref{fig:multiclass_acquisition_recall_matrix}).

\clearpage

\section{Class-specific PPV and recall estimates}
\label{app:full_multiclass_metrics}

\begin{figure}[pos=h]
    \centering
    \includegraphics[width=0.9\linewidth]{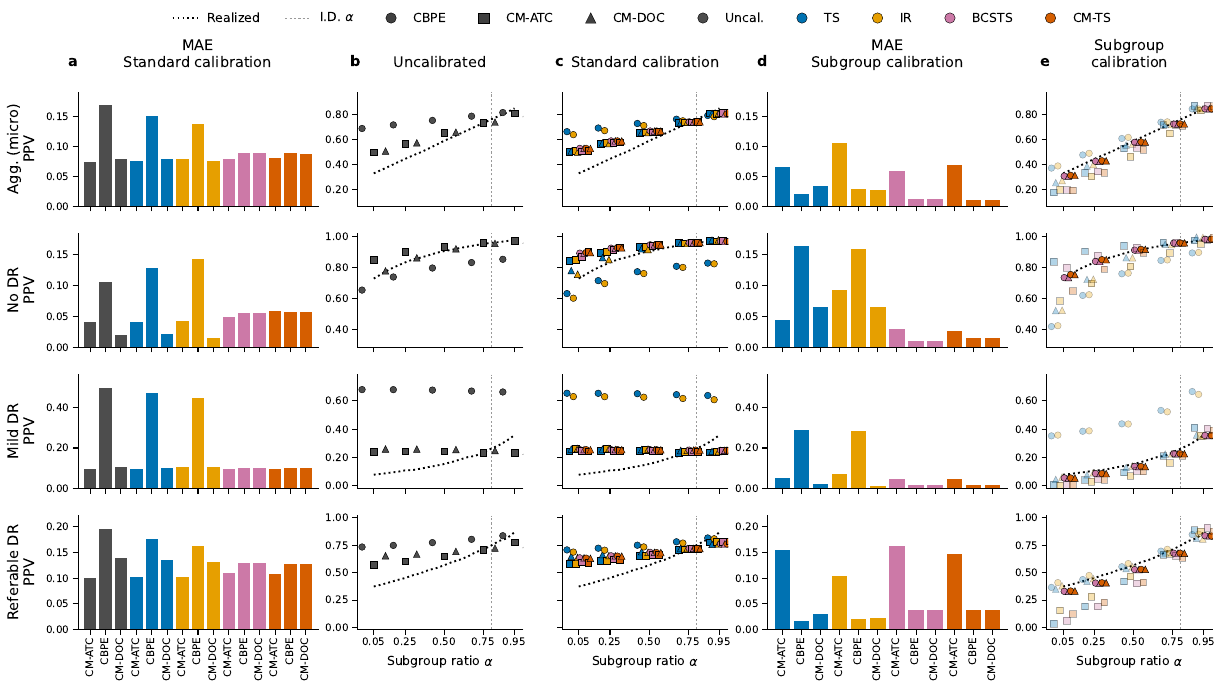}
    \caption{PPV estimation under multi-class acquisition shift on EyePACS. Rows show aggregated PPV (micro-averaged, equivalent to accuracy), followed by PPV for no DR, mild DR, and referable DR. Columns show mean absolute estimation error without mitigation (\textbf{a}), estimates from uncalibrated scores (\textbf{b}), estimates after standard calibration (\textbf{c}), mean absolute estimation error with subgroup calibration (\textbf{d}), and the corresponding estimates (\textbf{e}). Dotted black curves show realized PPV; markers denote estimators and colours denote calibration methods. The vertical grey dotted line marks the in-distribution subgroup ratio \(\alpha=0.8\). MAEs summarize per-resample errors across the evaluated shift levels; markers display five selected shift levels. Model predictions remain fixed across calibrators.}
    \label{fig:multiclass_acquisition_full_ppv}
\end{figure}

\begin{figure}[pos=h]
    \centering
    \includegraphics[width=0.9\linewidth]{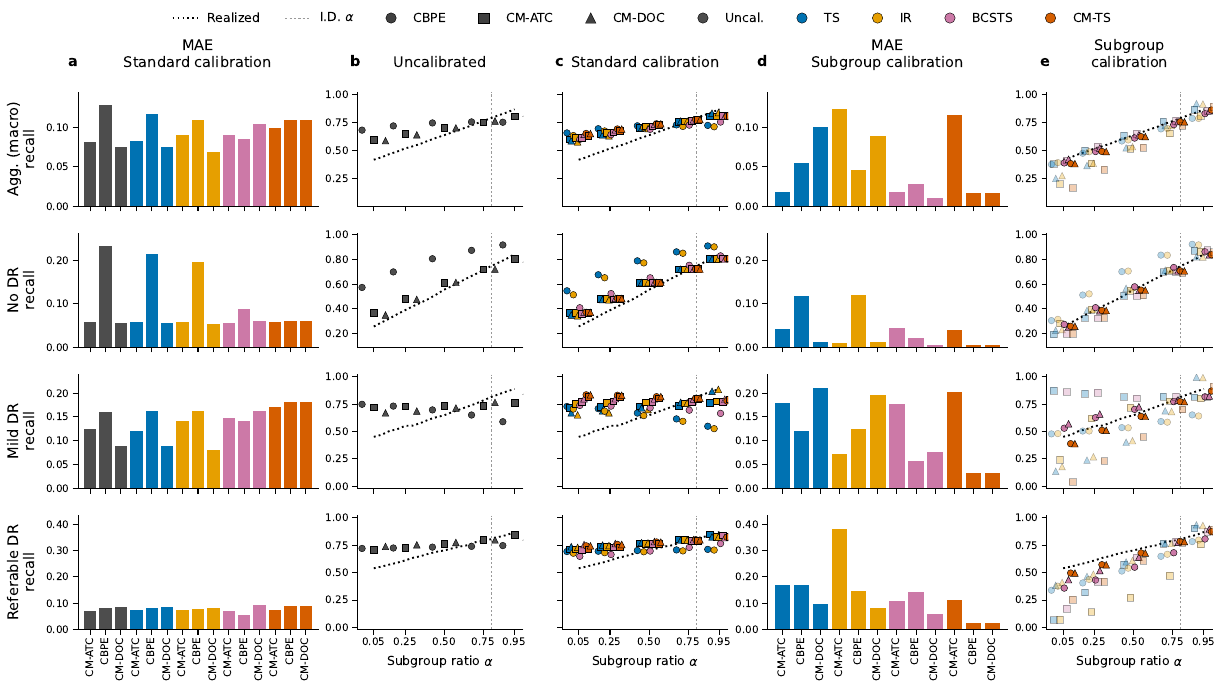}
    \caption{Recall estimation under multi-class acquisition shift on EyePACS. Rows show macro recall (balanced accuracy), followed by recall for no DR, mild DR, and referable DR. Columns show mean absolute estimation error without mitigation (\textbf{a}), estimates from uncalibrated scores (\textbf{b}), estimates after standard calibration (\textbf{c}), mean absolute estimation error with subgroup calibration (\textbf{d}), and the corresponding estimates (\textbf{e}). Dotted black curves show realized recall; markers denote estimators and colours denote calibration methods. The vertical grey dotted line marks the in-distribution subgroup ratio \(\alpha=0.8\). MAEs summarize per-resample errors across the evaluated shift levels; markers display five selected shift levels. Model predictions remain fixed across calibrators.}
    \label{fig:multiclass_acquisition_recall_matrix}
\end{figure}

\begin{figure}[pos=h]
    \centering
    \includegraphics[width=0.9\linewidth]{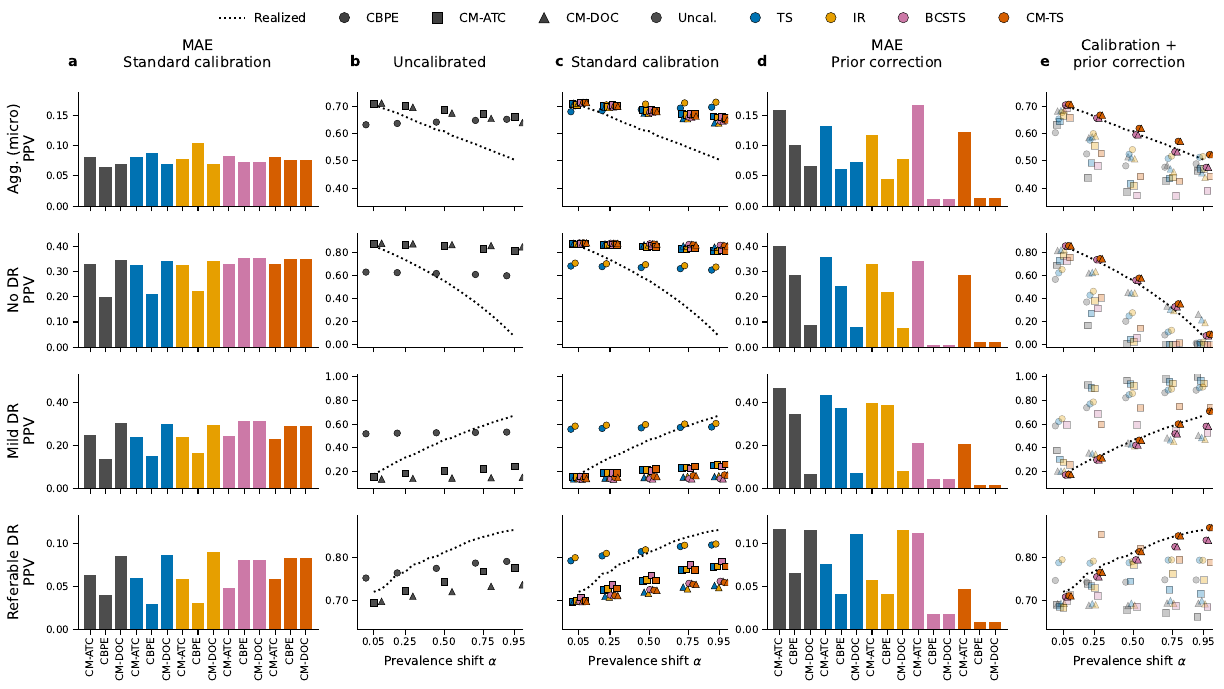}
    \caption{PPV estimation under multi-class prevalence shift on EyePACS. Rows show aggregated PPV (micro-averaged, equivalent to accuracy), followed by PPV for no DR, mild DR, and referable DR. Columns show mean absolute estimation error without mitigation (\textbf{a}), estimates from uncalibrated scores (\textbf{b}), estimates after standard calibration (\textbf{c}), mean absolute estimation error with oracle prior correction (\textbf{d}), and the corresponding estimates (\textbf{e}). Dotted black curves show realized PPV; markers denote estimators and colours denote calibration methods.}
    \label{fig:multiclass_prevalence_full_ppv}
\end{figure}

\begin{figure}[pos=h]
    \centering
    \includegraphics[width=\linewidth]{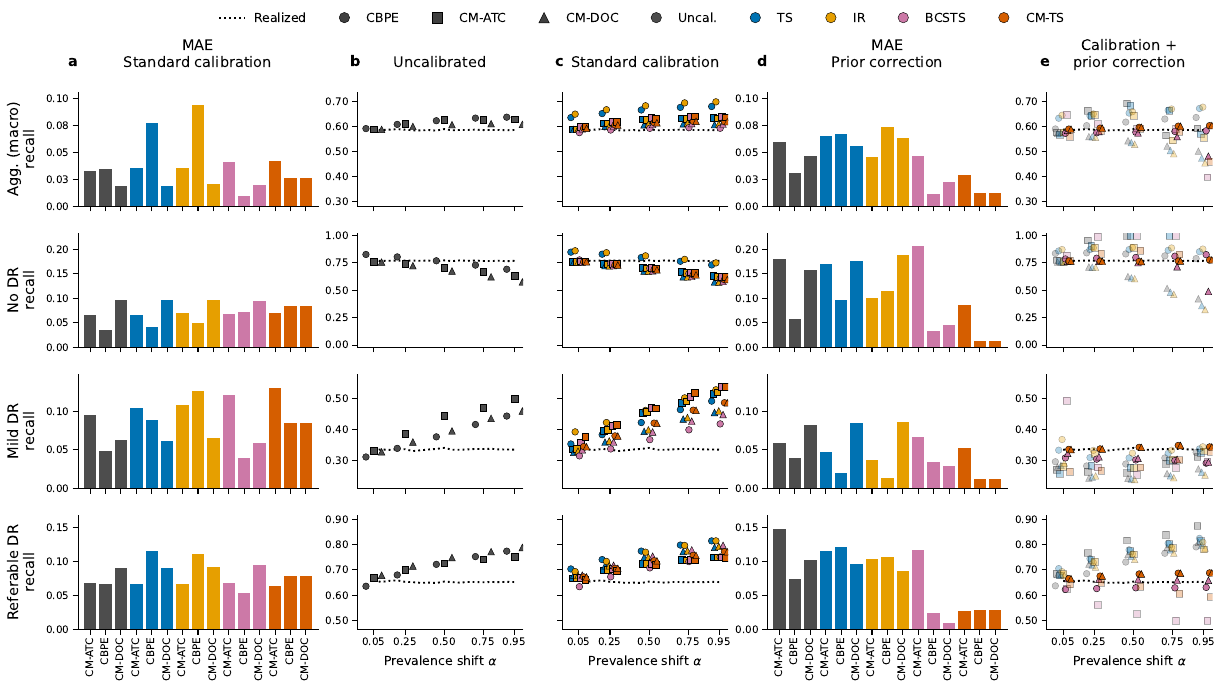}
    \caption{Recall estimation under multi-class prevalence shift on EyePACS. Rows show macro recall (balanced accuracy), followed by recall for no DR, mild DR, and referable DR. Columns as in Fig.~\ref{fig:multiclass_prevalence_full_ppv}. Dotted black curves show realized recall; markers denote estimators and colours denote calibration methods.}
    \label{fig:multiclass_prevalence_full_recall}
\end{figure}

Figure~\ref{fig:multiclass_shift} shows a selection of the multi-class metrics. Figures~\ref{fig:multiclass_acquisition_full_ppv} and~\ref{fig:multiclass_prevalence_full_ppv} show aggregated PPV and the PPV of every class under acquisition and prevalence shift, respectively; Figures~\ref{fig:multiclass_acquisition_recall_matrix} and~\ref{fig:multiclass_prevalence_full_recall} show macro recall and the recall of every class.

\clearpage
\section{Statistical tests}
\label{app:stat_tests}
We quantified uncertainty with a paired bootstrap over the images of the test split
(Sec.~\ref{sec:statistical_analysis}). Each test compared, for one estimator and
setting, the MAE obtained with our proposed shift-aware mitigation framework (subgroup calibration or prior
correction with oracle or EM-estimated priors, combined with BCSTS in the binary and
CM-TS in the multi-class setting) with that of the best standard calibration without
mitigation (TS, IR, BCSTS, or CM-TS, whichever yielded the lowest MAE for that
estimator). Both MAEs were averaged over all reported metrics, shift levels, and
resamples. In each of $2{,}000$ replicates, every test image
received a Poisson(1) weight~\citep{Hanley2006Creating}. The weights were shared across shift levels,
resamples, and methods, and within each resampled test set they were rescaled per
class (prevalence shift) or per subgroup (acquisition shift), so that the shift
levels remained as designed. Calibrators and all quantities fitted on the validation
set were kept fixed, whereas EM was rerun in every replicate. The two-sided
$p$-value is twice the smaller of the fractions of replicates with a non-positive
and a non-negative MAE difference, with a lower bound of $1/2{,}000$.

Table~\ref{tab:stat_tests} reports all 18 tests. For CBPE and CM-DoC, the proposed
mitigation framework had the lower MAE in each of the $2{,}000$ replicates of every test. For CM-ATC,
subgroup calibration increased the error under binary acquisition shift and did not
change it significantly under multi-class acquisition shift, whereas prior correction
reduced it slightly in the binary setting and, in the multi-class setting,
significantly only with EM-estimated priors. As secondary analyses, we compared the same two
configurations for each metric separately (without multiplicity correction). For
CBPE and CM-DoC, 63 of the 72 comparisons favoured the proposed mitigation at $p<0.05$, and
none favoured standard calibration; the nine remaining differences concerned
class-specific multi-class metrics or macro recall. For CM-ATC, 6 of 36 comparisons
favoured the proposed mitigation and 6 favoured standard calibration.

\begin{table}[pos=h]
\centering
\caption{Paired bootstrap tests of our proposed shift-aware mitigation framework
against the best standard calibration. Each row compares, for one estimator, a
calibration with shift-aware mitigation (\checkmark: subgroup calibration under
acquisition shift, prior correction with oracle priors or, marked EM, with
EM-estimated priors under prevalence shift) with the standard calibration without
mitigation that yielded the lowest MAE for that estimator (TS, IR, BCSTS,
or CM-TS). MAE: observed MAE averaged over all reported metrics (binary: PPV, NPV,
accuracy, balanced accuracy; multi-class: aggregated and class-specific PPV and
recall), shift levels, and resamples. $\Delta$: MAE difference (mitigated minus
standard) $\pm$ bootstrap standard error. Ratio: standard MAE divided by mitigated
MAE. Wins: replicates (of $2{,}000$) in which the mitigated configuration had the
lower MAE. $p_{\mathrm{Holm}}$: Holm-adjusted over all 18 tests; 0.009 is the
smallest attainable value with $2{,}000$ replicates and 18 tests. Differences with
$p_{\mathrm{Holm}} < 0.05$ are considered significant: bold values indicate a
significantly lower MAE with the proposed mitigation, $^{\dagger}$ a significantly
higher MAE than with standard calibration.}
\label{tab:stat_tests}
\small
\setlength{\tabcolsep}{3pt}
\resizebox{\linewidth}{!}{%
\begin{tabular}{ll lcc@{\hspace{12pt}}lc ccrc}
\toprule
 & & \multicolumn{3}{c}{Proposed shift-aware mitigation}
  & \multicolumn{2}{c}{Best standard calibration} & & & & \\
\cmidrule(lr){3-5}\cmidrule(lr){6-7}
Setting & Estimator & Calibration & Mitigated & MAE & Calibration & MAE & $\Delta$
  & Ratio & Wins & $p_{\mathrm{Holm}}$ \\
\midrule
Binary, acquisition & CBPE & BCSTS & \checkmark & 0.009 & BCSTS & 0.086
  & $-0.078 \pm 0.005$ & 9.93 & 2000 & \textbf{0.009} \\
 & CM-DoC & BCSTS & \checkmark & 0.009 & TS & 0.086
  & $-0.078 \pm 0.005$ & 9.95 & 2000 & \textbf{0.009} \\
 & CM-ATC & BCSTS & \checkmark & 0.078 & IR & 0.053
  & $0.025 \pm 0.008$ & 0.68 & 3 & 0.012$^{\dagger}$ \\
\addlinespace[2pt]
Binary, prevalence & CBPE & BCSTS & \checkmark & 0.010 & IR & 0.092
  & $-0.082 \pm 0.001$ & 9.26 & 2000 & \textbf{0.009} \\
 & CBPE & BCSTS & \checkmark\,(EM) & 0.012 & IR & 0.092
  & $-0.079 \pm 0.001$ & 7.36 & 2000 & \textbf{0.009} \\
 & CM-DoC & BCSTS & \checkmark & 0.010 & BCSTS & 0.095
  & $-0.085 \pm 0.001$ & 9.55 & 2000 & \textbf{0.009} \\
 & CM-DoC & BCSTS & \checkmark\,(EM) & 0.013 & BCSTS & 0.095
  & $-0.083 \pm 0.001$ & 7.61 & 2000 & \textbf{0.009} \\
 & CM-ATC & BCSTS & \checkmark & 0.071 & TS & 0.079
  & $-0.008 \pm 0.001$ & 1.11 & 2000 & \textbf{0.009} \\
 & CM-ATC & BCSTS & \checkmark\,(EM) & 0.073 & TS & 0.079
  & $-0.006 \pm 0.001$ & 1.09 & 2000 & \textbf{0.009} \\
\addlinespace[2pt]
Multi-class, acquisition & CBPE & CM-TS & \checkmark & 0.020 & BCSTS & 0.093
  & $-0.074 \pm 0.010$ & 4.73 & 2000 & \textbf{0.009} \\
 & CM-DoC & CM-TS & \checkmark & 0.020 & IR & 0.076
  & $-0.057 \pm 0.011$ & 3.87 & 2000 & \textbf{0.009} \\
 & CM-ATC & CM-TS & \checkmark & 0.094 & TS & 0.081
  & $0.013 \pm 0.018$ & 0.87 & 475 & 0.475 \\
\addlinespace[2pt]
Multi-class, prevalence & CBPE & CM-TS & \checkmark & 0.016 & TS & 0.100
  & $-0.084 \pm 0.004$ & 6.30 & 2000 & \textbf{0.009} \\
 & CBPE & CM-TS & \checkmark\,(EM) & 0.047 & TS & 0.100
  & $-0.053 \pm 0.008$ & 2.14 & 2000 & \textbf{0.009} \\
 & CM-DoC & CM-TS & \checkmark & 0.016 & TS & 0.134
  & $-0.118 \pm 0.003$ & 8.43 & 2000 & \textbf{0.009} \\
 & CM-DoC & CM-TS & \checkmark\,(EM) & 0.047 & TS & 0.134
  & $-0.087 \pm 0.007$ & 2.86 & 2000 & \textbf{0.009} \\
 & CM-ATC & CM-TS & \checkmark & 0.107 & IR & 0.122
  & $-0.015 \pm 0.007$ & 1.14 & 1952 & 0.096 \\
 & CM-ATC & CM-TS & \checkmark\,(EM) & 0.078 & IR & 0.122
  & $-0.045 \pm 0.015$ & 1.57 & 1992 & \textbf{0.024} \\
\bottomrule
\end{tabular}%
}
\end{table}

\clearpage
\section{Per-metric estimation errors}
\label{app:per_metric_mae}
Tables~\ref{tab:mitigation_mae}--\ref{tab:mitigation_mae_mc_prevalence} report the MAE of every estimator--calibrator combination, for each metric separately and averaged over the four metrics, with standard calibration and with shift-aware mitigation (subgroup calibration for acquisition shift, oracle prior correction for prevalence shift). Each value is the MAE averaged over the shift levels and the 20 resampled test sets (Sec.~\ref{sec:shift_protocols}), together with its bootstrap standard error (Sec.~\ref{sec:statistical_analysis}, Appendix~\ref{app:stat_tests}). Subgroup calibration is not defined for uncalibrated scores.

\begin{table}[pos=h]
\centering
\caption{MAE of all estimator--calibrator combinations under binary acquisition shift, with standard and subgroup calibration. Values are the MAE averaged over the 20 resampled test sets $\pm$ its bootstrap standard error (Appendix~\ref{app:stat_tests}); the last column averages the four metrics. Lowest MAE per column in bold.}
\label{tab:mitigation_mae}
\small
\setlength{\tabcolsep}{4pt}
\begin{tabular}{llccccc}
\toprule
Estimator & Calibration & PPV & NPV & Acc. & Bal.\ acc. & Mean \\
\midrule
\multicolumn{7}{l}{\textit{Standard calibration}}\\
\quad CBPE & Uncal. & 0.161 $\pm$ 0.007 & 0.053 $\pm$ 0.003 & 0.095 $\pm$ 0.004 & 0.093 $\pm$ 0.004 & 0.101 $\pm$ 0.004 \\
 & TS & 0.149 $\pm$ 0.006 & 0.050 $\pm$ 0.003 & 0.087 $\pm$ 0.003 & 0.086 $\pm$ 0.003 & 0.093 $\pm$ 0.003 \\
 & CSTS & 0.110 $\pm$ 0.006 & 0.068 $\pm$ 0.004 & 0.088 $\pm$ 0.003 & 0.089 $\pm$ 0.003 & 0.089 $\pm$ 0.003 \\
 & IR & 0.151 $\pm$ 0.006 & 0.050 $\pm$ 0.003 & 0.089 $\pm$ 0.003 & 0.087 $\pm$ 0.003 & 0.094 $\pm$ 0.003 \\
 & BCSTS & 0.102 $\pm$ 0.006 & 0.071 $\pm$ 0.004 & 0.086 $\pm$ 0.003 & 0.087 $\pm$ 0.003 & 0.086 $\pm$ 0.003 \\
\addlinespace[2pt]
\quad CM-DoC & Uncal. & 0.111 $\pm$ 0.006 & 0.065 $\pm$ 0.004 & 0.086 $\pm$ 0.003 & 0.087 $\pm$ 0.003 & 0.087 $\pm$ 0.003 \\
 & TS & 0.110 $\pm$ 0.006 & 0.064 $\pm$ 0.004 & 0.086 $\pm$ 0.003 & 0.086 $\pm$ 0.003 & 0.086 $\pm$ 0.003 \\
 & CSTS & 0.110 $\pm$ 0.006 & 0.068 $\pm$ 0.004 & 0.088 $\pm$ 0.003 & 0.089 $\pm$ 0.003 & 0.089 $\pm$ 0.003 \\
 & IR & 0.111 $\pm$ 0.006 & 0.064 $\pm$ 0.004 & 0.086 $\pm$ 0.003 & 0.086 $\pm$ 0.003 & 0.087 $\pm$ 0.003 \\
 & BCSTS & 0.103 $\pm$ 0.006 & 0.071 $\pm$ 0.004 & 0.086 $\pm$ 0.003 & 0.087 $\pm$ 0.003 & 0.087 $\pm$ 0.003 \\
\addlinespace[2pt]
\quad CM-ATC & Uncal. & 0.058 $\pm$ 0.008 & 0.049 $\pm$ 0.005 & 0.053 $\pm$ 0.004 & 0.055 $\pm$ 0.004 & 0.054 $\pm$ 0.004 \\
 & TS & 0.058 $\pm$ 0.008 & 0.049 $\pm$ 0.005 & 0.053 $\pm$ 0.004 & 0.055 $\pm$ 0.004 & 0.054 $\pm$ 0.004 \\
 & CSTS & 0.058 $\pm$ 0.008 & 0.049 $\pm$ 0.005 & 0.053 $\pm$ 0.004 & 0.055 $\pm$ 0.004 & 0.054 $\pm$ 0.004 \\
 & IR & 0.057 $\pm$ 0.007 & 0.050 $\pm$ 0.005 & 0.051 $\pm$ 0.004 & 0.054 $\pm$ 0.004 & 0.053 $\pm$ 0.004 \\
 & BCSTS & 0.058 $\pm$ 0.008 & 0.049 $\pm$ 0.005 & 0.053 $\pm$ 0.004 & 0.055 $\pm$ 0.004 & 0.054 $\pm$ 0.004 \\
\midrule
\multicolumn{7}{l}{\textit{Subgroup calibration}}\\
\quad CBPE & TS & 0.065 $\pm$ 0.006 & 0.065 $\pm$ 0.005 & 0.007 $\pm$ 0.001 & 0.009 $\pm$ 0.002 & 0.037 $\pm$ 0.002 \\
 & CSTS & 0.034 $\pm$ 0.006 & \textbf{0.011} $\pm$ 0.003 & 0.013 $\pm$ 0.003 & 0.012 $\pm$ 0.003 & 0.017 $\pm$ 0.002 \\
 & IR & 0.065 $\pm$ 0.006 & 0.063 $\pm$ 0.005 & \textbf{0.006} $\pm$ 0.001 & \textbf{0.008} $\pm$ 0.002 & 0.036 $\pm$ 0.002 \\
 & BCSTS & \textbf{0.007} $\pm$ 0.002 & 0.012 $\pm$ 0.003 & 0.008 $\pm$ 0.002 & \textbf{0.008} $\pm$ 0.002 & \textbf{0.009} $\pm$ 0.002 \\
\addlinespace[2pt]
\quad CM-DoC & TS & 0.020 $\pm$ 0.004 & 0.028 $\pm$ 0.004 & 0.008 $\pm$ 0.002 & 0.009 $\pm$ 0.002 & 0.016 $\pm$ 0.002 \\
 & CSTS & 0.023 $\pm$ 0.005 & \textbf{0.011} $\pm$ 0.003 & 0.009 $\pm$ 0.002 & 0.009 $\pm$ 0.002 & 0.013 $\pm$ 0.002 \\
 & IR & 0.020 $\pm$ 0.004 & 0.027 $\pm$ 0.004 & 0.008 $\pm$ 0.002 & 0.009 $\pm$ 0.002 & 0.016 $\pm$ 0.002 \\
 & BCSTS & \textbf{0.007} $\pm$ 0.002 & \textbf{0.011} $\pm$ 0.003 & 0.008 $\pm$ 0.002 & \textbf{0.008} $\pm$ 0.002 & \textbf{0.009} $\pm$ 0.002 \\
\addlinespace[2pt]
\quad CM-ATC & TS & 0.109 $\pm$ 0.007 & 0.053 $\pm$ 0.006 & 0.079 $\pm$ 0.005 & 0.083 $\pm$ 0.005 & 0.081 $\pm$ 0.005 \\
 & CSTS & 0.132 $\pm$ 0.007 & 0.040 $\pm$ 0.006 & 0.083 $\pm$ 0.005 & 0.087 $\pm$ 0.005 & 0.086 $\pm$ 0.005 \\
 & IR & 0.110 $\pm$ 0.007 & 0.037 $\pm$ 0.005 & 0.060 $\pm$ 0.004 & 0.075 $\pm$ 0.004 & 0.070 $\pm$ 0.004 \\
 & BCSTS & 0.094 $\pm$ 0.007 & 0.062 $\pm$ 0.006 & 0.077 $\pm$ 0.005 & 0.080 $\pm$ 0.005 & 0.078 $\pm$ 0.005 \\
\bottomrule
\end{tabular}
\end{table}

\begin{table}[pos=h]
\centering
\caption{MAE of all estimator--calibrator combinations under binary prevalence shift, without and with oracle prior correction. Values are the MAE averaged over the 20 resampled test sets $\pm$ its bootstrap standard error (Appendix~\ref{app:stat_tests}); the last column averages the four metrics. Lowest MAE per column in bold.}
\label{tab:mae_binary_prevalence}
\small
\setlength{\tabcolsep}{4pt}
\begin{tabular}{llccccc}
\toprule
Estimator & Calibration & PPV & NPV & Acc. & Bal.\ acc. & Mean \\
\midrule
\multicolumn{7}{l}{\textit{Standard calibration}}\\
\quad CBPE & Uncal. & 0.158 $\pm$ 0.001 & 0.149 $\pm$ 0.002 & 0.015 $\pm$ 0.001 & 0.023 $\pm$ 0.001 & 0.086 $\pm$ 0.001 \\
 & TS & 0.161 $\pm$ 0.001 & 0.147 $\pm$ 0.002 & 0.018 $\pm$ 0.002 & 0.043 $\pm$ 0.003 & 0.092 $\pm$ 0.001 \\
 & CSTS & 0.168 $\pm$ 0.001 & 0.150 $\pm$ 0.002 & 0.026 $\pm$ 0.002 & 0.041 $\pm$ 0.003 & 0.096 $\pm$ 0.001 \\
 & IR & 0.161 $\pm$ 0.001 & 0.148 $\pm$ 0.002 & 0.017 $\pm$ 0.002 & 0.041 $\pm$ 0.003 & 0.092 $\pm$ 0.001 \\
 & BCSTS & 0.164 $\pm$ 0.001 & 0.152 $\pm$ 0.002 & 0.024 $\pm$ 0.002 & 0.040 $\pm$ 0.003 & 0.095 $\pm$ 0.001 \\
\addlinespace[2pt]
\quad CM-DoC & Uncal. & 0.166 $\pm$ 0.001 & 0.149 $\pm$ 0.002 & 0.025 $\pm$ 0.002 & 0.041 $\pm$ 0.003 & 0.095 $\pm$ 0.001 \\
 & TS & 0.166 $\pm$ 0.001 & 0.149 $\pm$ 0.002 & 0.026 $\pm$ 0.002 & 0.041 $\pm$ 0.003 & 0.096 $\pm$ 0.001 \\
 & CSTS & 0.168 $\pm$ 0.001 & 0.149 $\pm$ 0.002 & 0.026 $\pm$ 0.002 & 0.041 $\pm$ 0.003 & 0.096 $\pm$ 0.001 \\
 & IR & 0.167 $\pm$ 0.001 & 0.150 $\pm$ 0.002 & 0.026 $\pm$ 0.002 & 0.041 $\pm$ 0.003 & 0.096 $\pm$ 0.001 \\
 & BCSTS & 0.164 $\pm$ 0.001 & 0.152 $\pm$ 0.002 & 0.024 $\pm$ 0.002 & 0.040 $\pm$ 0.003 & 0.095 $\pm$ 0.001 \\
\addlinespace[2pt]
\quad CM-ATC & Uncal. & 0.135 $\pm$ 0.002 & 0.124 $\pm$ 0.003 & 0.020 $\pm$ 0.002 & 0.039 $\pm$ 0.003 & 0.079 $\pm$ 0.001 \\
 & TS & 0.135 $\pm$ 0.002 & 0.124 $\pm$ 0.003 & 0.020 $\pm$ 0.002 & 0.039 $\pm$ 0.003 & 0.079 $\pm$ 0.001 \\
 & CSTS & 0.135 $\pm$ 0.002 & 0.124 $\pm$ 0.003 & 0.020 $\pm$ 0.002 & 0.039 $\pm$ 0.003 & 0.079 $\pm$ 0.001 \\
 & IR & 0.139 $\pm$ 0.002 & 0.125 $\pm$ 0.003 & 0.023 $\pm$ 0.002 & 0.044 $\pm$ 0.003 & 0.083 $\pm$ 0.001 \\
 & BCSTS & 0.135 $\pm$ 0.002 & 0.124 $\pm$ 0.003 & 0.020 $\pm$ 0.002 & 0.039 $\pm$ 0.003 & 0.079 $\pm$ 0.001 \\
\midrule
\multicolumn{7}{l}{\textit{Prior correction}}\\
\quad CBPE & Uncal. & 0.041 $\pm$ 0.003 & 0.015 $\pm$ 0.002 & 0.011 $\pm$ 0.001 & 0.015 $\pm$ 0.002 & 0.020 $\pm$ 0.001 \\
 & TS & 0.018 $\pm$ 0.002 & 0.042 $\pm$ 0.003 & 0.011 $\pm$ 0.001 & 0.014 $\pm$ 0.002 & 0.021 $\pm$ 0.001 \\
 & CSTS & 0.010 $\pm$ 0.001 & \textbf{0.010} $\pm$ 0.001 & \textbf{0.008} $\pm$ 0.001 & 0.012 $\pm$ 0.001 & \textbf{0.010} $\pm$ 0.001 \\
 & IR & 0.020 $\pm$ 0.002 & 0.042 $\pm$ 0.003 & 0.010 $\pm$ 0.001 & 0.013 $\pm$ 0.002 & 0.021 $\pm$ 0.001 \\
 & BCSTS & \textbf{0.008} $\pm$ 0.001 & 0.012 $\pm$ 0.002 & \textbf{0.008} $\pm$ 0.001 & \textbf{0.011} $\pm$ 0.001 & \textbf{0.010} $\pm$ 0.001 \\
\addlinespace[2pt]
\quad CM-DoC & Uncal. & 0.026 $\pm$ 0.001 & 0.011 $\pm$ 0.002 & 0.019 $\pm$ 0.001 & 0.039 $\pm$ 0.002 & 0.024 $\pm$ 0.001 \\
 & TS & 0.016 $\pm$ 0.001 & 0.020 $\pm$ 0.002 & 0.017 $\pm$ 0.001 & 0.039 $\pm$ 0.001 & 0.023 $\pm$ 0.001 \\
 & CSTS & 0.009 $\pm$ 0.001 & \textbf{0.010} $\pm$ 0.001 & \textbf{0.008} $\pm$ 0.001 & 0.012 $\pm$ 0.001 & \textbf{0.010} $\pm$ 0.001 \\
 & IR & 0.017 $\pm$ 0.001 & 0.021 $\pm$ 0.002 & 0.018 $\pm$ 0.001 & 0.041 $\pm$ 0.001 & 0.024 $\pm$ 0.001 \\
 & BCSTS & \textbf{0.008} $\pm$ 0.001 & 0.012 $\pm$ 0.002 & \textbf{0.008} $\pm$ 0.001 & 0.012 $\pm$ 0.001 & \textbf{0.010} $\pm$ 0.001 \\
\addlinespace[2pt]
\quad CM-ATC & Uncal. & 0.090 $\pm$ 0.001 & 0.087 $\pm$ 0.002 & 0.015 $\pm$ 0.001 & 0.058 $\pm$ 0.002 & 0.062 $\pm$ 0.001 \\
 & TS & 0.107 $\pm$ 0.001 & 0.109 $\pm$ 0.002 & 0.021 $\pm$ 0.001 & 0.056 $\pm$ 0.002 & 0.073 $\pm$ 0.001 \\
 & CSTS & 0.125 $\pm$ 0.001 & 0.082 $\pm$ 0.002 & 0.026 $\pm$ 0.001 & 0.059 $\pm$ 0.002 & 0.073 $\pm$ 0.001 \\
 & IR & 0.102 $\pm$ 0.001 & 0.108 $\pm$ 0.002 & 0.021 $\pm$ 0.001 & 0.063 $\pm$ 0.002 & 0.073 $\pm$ 0.001 \\
 & BCSTS & 0.107 $\pm$ 0.001 & 0.102 $\pm$ 0.002 & 0.020 $\pm$ 0.001 & 0.057 $\pm$ 0.002 & 0.071 $\pm$ 0.001 \\
\bottomrule
\end{tabular}
\end{table}

\begin{table}[pos=p]
\centering
\caption{PPV estimation error of all estimator--calibrator combinations under multi-class acquisition shift, with standard and subgroup calibration. Aggregated PPV is micro-averaged (equivalent to accuracy). Values are the MAE averaged over the 20 resampled test sets $\pm$ its bootstrap standard error (Appendix~\ref{app:stat_tests}); the last column averages the four metrics. Lowest MAE per column in bold.}
\label{tab:mae_mc_acquisition_ppv}
\small
\setlength{\tabcolsep}{4pt}
\begin{tabular}{llccccc}
\toprule
Estimator & Calibration & Agg.\ PPV & No DR & Mild DR & Ref.\ DR & Mean \\
\midrule
\multicolumn{7}{l}{\textit{Standard calibration}}\\
\quad CBPE & Uncal. & 0.169 $\pm$ 0.008 & 0.105 $\pm$ 0.012 & 0.499 $\pm$ 0.011 & 0.195 $\pm$ 0.016 & 0.242 $\pm$ 0.006 \\
 & TS & 0.151 $\pm$ 0.007 & 0.129 $\pm$ 0.012 & 0.473 $\pm$ 0.011 & 0.175 $\pm$ 0.015 & 0.232 $\pm$ 0.006 \\
 & IR & 0.138 $\pm$ 0.007 & 0.143 $\pm$ 0.013 & 0.448 $\pm$ 0.012 & 0.162 $\pm$ 0.015 & 0.223 $\pm$ 0.006 \\
 & BCSTS & 0.088 $\pm$ 0.005 & 0.056 $\pm$ 0.010 & 0.101 $\pm$ 0.007 & 0.129 $\pm$ 0.012 & 0.093 $\pm$ 0.006 \\
 & CM-TS & 0.088 $\pm$ 0.005 & 0.057 $\pm$ 0.010 & 0.101 $\pm$ 0.007 & 0.127 $\pm$ 0.013 & 0.093 $\pm$ 0.006 \\
\addlinespace[2pt]
\quad CM-DoC & Uncal. & 0.079 $\pm$ 0.006 & 0.020 $\pm$ 0.009 & 0.104 $\pm$ 0.009 & 0.138 $\pm$ 0.013 & 0.085 $\pm$ 0.006 \\
 & TS & 0.078 $\pm$ 0.006 & 0.021 $\pm$ 0.009 & 0.103 $\pm$ 0.008 & 0.136 $\pm$ 0.013 & 0.085 $\pm$ 0.006 \\
 & IR & 0.075 $\pm$ 0.006 & 0.014 $\pm$ 0.007 & 0.106 $\pm$ 0.009 & 0.131 $\pm$ 0.013 & 0.082 $\pm$ 0.006 \\
 & BCSTS & 0.088 $\pm$ 0.005 & 0.055 $\pm$ 0.010 & 0.102 $\pm$ 0.007 & 0.129 $\pm$ 0.012 & 0.094 $\pm$ 0.006 \\
 & CM-TS & 0.088 $\pm$ 0.005 & 0.057 $\pm$ 0.010 & 0.101 $\pm$ 0.007 & 0.127 $\pm$ 0.012 & 0.093 $\pm$ 0.006 \\
\addlinespace[2pt]
\quad CM-ATC & Uncal. & 0.074 $\pm$ 0.008 & 0.042 $\pm$ 0.012 & 0.094 $\pm$ 0.013 & 0.100 $\pm$ 0.016 & 0.077 $\pm$ 0.008 \\
 & TS & 0.075 $\pm$ 0.008 & 0.040 $\pm$ 0.012 & 0.096 $\pm$ 0.013 & 0.102 $\pm$ 0.016 & 0.078 $\pm$ 0.008 \\
 & IR & 0.079 $\pm$ 0.008 & 0.042 $\pm$ 0.012 & 0.104 $\pm$ 0.014 & 0.102 $\pm$ 0.016 & 0.082 $\pm$ 0.008 \\
 & BCSTS & 0.078 $\pm$ 0.007 & 0.049 $\pm$ 0.012 & 0.097 $\pm$ 0.013 & 0.110 $\pm$ 0.016 & 0.084 $\pm$ 0.008 \\
 & CM-TS & 0.081 $\pm$ 0.008 & 0.059 $\pm$ 0.012 & 0.095 $\pm$ 0.013 & 0.107 $\pm$ 0.017 & 0.086 $\pm$ 0.008 \\
\midrule
\multicolumn{7}{l}{\textit{Subgroup calibration}}\\
\quad CBPE & TS & 0.021 $\pm$ 0.006 & 0.163 $\pm$ 0.010 & 0.288 $\pm$ 0.009 & \textbf{0.016} $\pm$ 0.008 & 0.122 $\pm$ 0.004 \\
 & IR & 0.029 $\pm$ 0.007 & 0.159 $\pm$ 0.011 & 0.285 $\pm$ 0.009 & 0.020 $\pm$ 0.008 & 0.123 $\pm$ 0.004 \\
 & BCSTS & 0.012 $\pm$ 0.005 & \textbf{0.009} $\pm$ 0.005 & 0.017 $\pm$ 0.006 & 0.039 $\pm$ 0.014 & \textbf{0.019} $\pm$ 0.005 \\
 & CM-TS & \textbf{0.010} $\pm$ 0.004 & 0.015 $\pm$ 0.007 & 0.017 $\pm$ 0.006 & 0.038 $\pm$ 0.013 & 0.020 $\pm$ 0.005 \\
\addlinespace[2pt]
\quad CM-DoC & TS & 0.034 $\pm$ 0.006 & 0.065 $\pm$ 0.010 & 0.022 $\pm$ 0.007 & 0.031 $\pm$ 0.012 & 0.038 $\pm$ 0.006 \\
 & IR & 0.027 $\pm$ 0.006 & 0.064 $\pm$ 0.010 & \textbf{0.014} $\pm$ 0.006 & 0.022 $\pm$ 0.007 & 0.032 $\pm$ 0.005 \\
 & BCSTS & 0.012 $\pm$ 0.005 & \textbf{0.009} $\pm$ 0.005 & 0.017 $\pm$ 0.006 & 0.039 $\pm$ 0.014 & \textbf{0.019} $\pm$ 0.005 \\
 & CM-TS & \textbf{0.010} $\pm$ 0.004 & 0.015 $\pm$ 0.007 & 0.017 $\pm$ 0.006 & 0.038 $\pm$ 0.013 & 0.020 $\pm$ 0.005 \\
\addlinespace[2pt]
\quad CM-ATC & TS & 0.066 $\pm$ 0.006 & 0.044 $\pm$ 0.012 & 0.051 $\pm$ 0.007 & 0.155 $\pm$ 0.014 & 0.079 $\pm$ 0.005 \\
 & IR & 0.105 $\pm$ 0.006 & 0.093 $\pm$ 0.012 & 0.071 $\pm$ 0.008 & 0.104 $\pm$ 0.014 & 0.093 $\pm$ 0.007 \\
 & BCSTS & 0.059 $\pm$ 0.007 & 0.030 $\pm$ 0.011 & 0.044 $\pm$ 0.007 & 0.162 $\pm$ 0.015 & 0.074 $\pm$ 0.006 \\
 & CM-TS & 0.068 $\pm$ 0.007 & 0.026 $\pm$ 0.010 & 0.046 $\pm$ 0.007 & 0.146 $\pm$ 0.016 & 0.071 $\pm$ 0.007 \\
\bottomrule
\end{tabular}
\end{table}

\begin{table}[pos=p]
\centering
\caption{Recall estimation error of all estimator--calibrator combinations under multi-class acquisition shift, with standard and subgroup calibration. Aggregated recall is macro-averaged (balanced accuracy). Values are the MAE averaged over the 20 resampled test sets $\pm$ its bootstrap standard error (Appendix~\ref{app:stat_tests}); the last column averages the four metrics. Lowest MAE per column in bold.}
\label{tab:mae_mc_acquisition_recall}
\small
\setlength{\tabcolsep}{4pt}
\begin{tabular}{llccccc}
\toprule
Estimator & Calibration & Agg.\ recall & No DR & Mild DR & Ref.\ DR & Mean \\
\midrule
\multicolumn{7}{l}{\textit{Standard calibration}}\\
\quad CBPE & Uncal. & 0.129 $\pm$ 0.010 & 0.232 $\pm$ 0.006 & 0.159 $\pm$ 0.016 & 0.082 $\pm$ 0.010 & 0.150 $\pm$ 0.008 \\
 & TS & 0.118 $\pm$ 0.009 & 0.215 $\pm$ 0.006 & 0.162 $\pm$ 0.014 & 0.081 $\pm$ 0.007 & 0.144 $\pm$ 0.007 \\
 & IR & 0.109 $\pm$ 0.009 & 0.197 $\pm$ 0.006 & 0.162 $\pm$ 0.012 & 0.079 $\pm$ 0.006 & 0.137 $\pm$ 0.006 \\
 & BCSTS & 0.086 $\pm$ 0.009 & 0.088 $\pm$ 0.005 & 0.142 $\pm$ 0.018 & 0.056 $\pm$ 0.006 & 0.093 $\pm$ 0.008 \\
 & CM-TS & 0.110 $\pm$ 0.011 & 0.060 $\pm$ 0.004 & 0.182 $\pm$ 0.026 & 0.088 $\pm$ 0.014 & 0.110 $\pm$ 0.011 \\
\addlinespace[2pt]
\quad CM-DoC & Uncal. & 0.075 $\pm$ 0.011 & 0.056 $\pm$ 0.005 & 0.089 $\pm$ 0.022 & 0.085 $\pm$ 0.014 & 0.076 $\pm$ 0.010 \\
 & TS & 0.075 $\pm$ 0.011 & 0.056 $\pm$ 0.005 & 0.090 $\pm$ 0.022 & 0.084 $\pm$ 0.014 & 0.076 $\pm$ 0.010 \\
 & IR & 0.070 $\pm$ 0.011 & 0.054 $\pm$ 0.005 & 0.080 $\pm$ 0.021 & 0.081 $\pm$ 0.014 & 0.071 $\pm$ 0.010 \\
 & BCSTS & 0.105 $\pm$ 0.011 & 0.061 $\pm$ 0.004 & 0.162 $\pm$ 0.026 & 0.094 $\pm$ 0.014 & 0.105 $\pm$ 0.011 \\
 & CM-TS & 0.110 $\pm$ 0.011 & 0.060 $\pm$ 0.004 & 0.182 $\pm$ 0.026 & 0.088 $\pm$ 0.014 & 0.110 $\pm$ 0.011 \\
\addlinespace[2pt]
\quad CM-ATC & Uncal. & 0.082 $\pm$ 0.013 & 0.057 $\pm$ 0.006 & 0.124 $\pm$ 0.025 & 0.071 $\pm$ 0.018 & 0.084 $\pm$ 0.012 \\
 & TS & 0.083 $\pm$ 0.013 & 0.058 $\pm$ 0.006 & 0.121 $\pm$ 0.025 & 0.076 $\pm$ 0.018 & 0.084 $\pm$ 0.012 \\
 & IR & 0.091 $\pm$ 0.013 & 0.059 $\pm$ 0.006 & 0.142 $\pm$ 0.028 & 0.076 $\pm$ 0.017 & 0.092 $\pm$ 0.012 \\
 & BCSTS & 0.091 $\pm$ 0.013 & 0.056 $\pm$ 0.006 & 0.148 $\pm$ 0.029 & 0.072 $\pm$ 0.016 & 0.092 $\pm$ 0.012 \\
 & CM-TS & 0.100 $\pm$ 0.013 & 0.058 $\pm$ 0.006 & 0.171 $\pm$ 0.030 & 0.073 $\pm$ 0.016 & 0.101 $\pm$ 0.013 \\
\midrule
\multicolumn{7}{l}{\textit{Subgroup calibration}}\\
\quad CBPE & TS & 0.055 $\pm$ 0.011 & 0.118 $\pm$ 0.005 & 0.120 $\pm$ 0.018 & 0.171 $\pm$ 0.017 & 0.116 $\pm$ 0.009 \\
 & IR & 0.046 $\pm$ 0.010 & 0.121 $\pm$ 0.005 & 0.124 $\pm$ 0.018 & 0.145 $\pm$ 0.016 & 0.109 $\pm$ 0.008 \\
 & BCSTS & 0.028 $\pm$ 0.009 & 0.022 $\pm$ 0.004 & 0.058 $\pm$ 0.018 & 0.141 $\pm$ 0.017 & 0.062 $\pm$ 0.006 \\
 & CM-TS & 0.017 $\pm$ 0.008 & \textbf{0.005} $\pm$ 0.002 & \textbf{0.032} $\pm$ 0.014 & \textbf{0.025} $\pm$ 0.011 & \textbf{0.020} $\pm$ 0.007 \\
\addlinespace[2pt]
\quad CM-DoC & TS & 0.101 $\pm$ 0.011 & 0.011 $\pm$ 0.001 & 0.211 $\pm$ 0.027 & 0.095 $\pm$ 0.015 & 0.105 $\pm$ 0.010 \\
 & IR & 0.090 $\pm$ 0.011 & 0.013 $\pm$ 0.001 & 0.195 $\pm$ 0.027 & 0.083 $\pm$ 0.014 & 0.095 $\pm$ 0.011 \\
 & BCSTS & \textbf{0.011} $\pm$ 0.004 & \textbf{0.005} $\pm$ 0.002 & 0.077 $\pm$ 0.022 & 0.058 $\pm$ 0.014 & 0.038 $\pm$ 0.007 \\
 & CM-TS & 0.017 $\pm$ 0.008 & \textbf{0.005} $\pm$ 0.002 & \textbf{0.032} $\pm$ 0.014 & \textbf{0.025} $\pm$ 0.011 & \textbf{0.020} $\pm$ 0.007 \\
\addlinespace[2pt]
\quad CM-ATC & TS & 0.018 $\pm$ 0.005 & 0.041 $\pm$ 0.005 & 0.179 $\pm$ 0.028 & 0.169 $\pm$ 0.017 & 0.102 $\pm$ 0.008 \\
 & IR & 0.123 $\pm$ 0.016 & 0.010 $\pm$ 0.001 & 0.073 $\pm$ 0.014 & 0.383 $\pm$ 0.017 & 0.147 $\pm$ 0.007 \\
 & BCSTS & 0.019 $\pm$ 0.005 & 0.043 $\pm$ 0.005 & 0.176 $\pm$ 0.028 & 0.109 $\pm$ 0.018 & 0.087 $\pm$ 0.009 \\
 & CM-TS & 0.116 $\pm$ 0.014 & 0.039 $\pm$ 0.005 & 0.201 $\pm$ 0.033 & 0.111 $\pm$ 0.019 & 0.117 $\pm$ 0.014 \\
\bottomrule
\end{tabular}
\end{table}

\begin{table}[pos=p]
\centering
\caption{PPV estimation error of all estimator--calibrator combinations under multi-class prevalence shift, without and with oracle prior correction. Aggregated PPV is micro-averaged (equivalent to accuracy). Values are the MAE averaged over the 20 resampled test sets $\pm$ its bootstrap standard error (Appendix~\ref{app:stat_tests}); the last column averages the four metrics. Lowest MAE per column in bold.}
\label{tab:mae_mc_prevalence_ppv}
\small
\setlength{\tabcolsep}{4pt}
\begin{tabular}{llccccc}
\toprule
Estimator & Calibration & Agg.\ PPV & No DR & Mild DR & Ref.\ DR & Mean \\
\midrule
\multicolumn{7}{l}{\textit{Standard calibration}}\\
\quad CBPE & Uncal. & 0.065 $\pm$ 0.005 & 0.199 $\pm$ 0.003 & 0.137 $\pm$ 0.005 & 0.040 $\pm$ 0.008 & 0.110 $\pm$ 0.003 \\
 & TS & 0.087 $\pm$ 0.008 & 0.212 $\pm$ 0.004 & 0.150 $\pm$ 0.008 & 0.030 $\pm$ 0.004 & 0.120 $\pm$ 0.005 \\
 & IR & 0.103 $\pm$ 0.009 & 0.222 $\pm$ 0.005 & 0.164 $\pm$ 0.011 & 0.031 $\pm$ 0.004 & 0.130 $\pm$ 0.006 \\
 & BCSTS & 0.073 $\pm$ 0.013 & 0.352 $\pm$ 0.008 & 0.312 $\pm$ 0.019 & 0.081 $\pm$ 0.012 & 0.205 $\pm$ 0.005 \\
 & CM-TS & 0.076 $\pm$ 0.013 & 0.350 $\pm$ 0.008 & 0.292 $\pm$ 0.020 & 0.083 $\pm$ 0.012 & 0.200 $\pm$ 0.005 \\
\addlinespace[2pt]
\quad CM-DoC & Uncal. & 0.070 $\pm$ 0.013 & 0.345 $\pm$ 0.008 & 0.305 $\pm$ 0.019 & 0.086 $\pm$ 0.012 & 0.202 $\pm$ 0.005 \\
 & TS & 0.069 $\pm$ 0.013 & 0.343 $\pm$ 0.008 & 0.301 $\pm$ 0.019 & 0.087 $\pm$ 0.012 & 0.200 $\pm$ 0.005 \\
 & IR & 0.069 $\pm$ 0.013 & 0.342 $\pm$ 0.008 & 0.296 $\pm$ 0.019 & 0.090 $\pm$ 0.012 & 0.199 $\pm$ 0.005 \\
 & BCSTS & 0.073 $\pm$ 0.013 & 0.352 $\pm$ 0.008 & 0.312 $\pm$ 0.019 & 0.081 $\pm$ 0.012 & 0.205 $\pm$ 0.005 \\
 & CM-TS & 0.076 $\pm$ 0.013 & 0.350 $\pm$ 0.008 & 0.292 $\pm$ 0.020 & 0.083 $\pm$ 0.012 & 0.200 $\pm$ 0.005 \\
\addlinespace[2pt]
\quad CM-ATC & Uncal. & 0.081 $\pm$ 0.013 & 0.330 $\pm$ 0.012 & 0.247 $\pm$ 0.025 & 0.063 $\pm$ 0.016 & 0.180 $\pm$ 0.007 \\
 & TS & 0.081 $\pm$ 0.013 & 0.327 $\pm$ 0.012 & 0.240 $\pm$ 0.026 & 0.061 $\pm$ 0.015 & 0.177 $\pm$ 0.007 \\
 & IR & 0.078 $\pm$ 0.013 & 0.325 $\pm$ 0.012 & 0.238 $\pm$ 0.026 & 0.059 $\pm$ 0.015 & 0.175 $\pm$ 0.007 \\
 & BCSTS & 0.083 $\pm$ 0.013 & 0.331 $\pm$ 0.012 & 0.244 $\pm$ 0.023 & 0.049 $\pm$ 0.015 & 0.177 $\pm$ 0.007 \\
 & CM-TS & 0.081 $\pm$ 0.013 & 0.330 $\pm$ 0.013 & 0.232 $\pm$ 0.024 & 0.059 $\pm$ 0.015 & 0.175 $\pm$ 0.007 \\
\midrule
\multicolumn{7}{l}{\textit{Prior correction}}\\
\quad CBPE & Uncal. & 0.100 $\pm$ 0.006 & 0.284 $\pm$ 0.008 & 0.347 $\pm$ 0.019 & 0.066 $\pm$ 0.010 & 0.199 $\pm$ 0.004 \\
 & TS & 0.061 $\pm$ 0.006 & 0.243 $\pm$ 0.008 & 0.374 $\pm$ 0.019 & 0.041 $\pm$ 0.006 & 0.180 $\pm$ 0.003 \\
 & IR & 0.045 $\pm$ 0.006 & 0.220 $\pm$ 0.008 & 0.387 $\pm$ 0.019 & 0.042 $\pm$ 0.005 & 0.174 $\pm$ 0.003 \\
 & BCSTS & \textbf{0.012} $\pm$ 0.005 & \textbf{0.009} $\pm$ 0.004 & 0.044 $\pm$ 0.014 & 0.019 $\pm$ 0.008 & 0.021 $\pm$ 0.006 \\
 & CM-TS & 0.014 $\pm$ 0.005 & 0.023 $\pm$ 0.007 & \textbf{0.017} $\pm$ 0.008 & \textbf{0.009} $\pm$ 0.005 & 0.016 $\pm$ 0.004 \\
\addlinespace[2pt]
\quad CM-DoC & Uncal. & 0.067 $\pm$ 0.008 & 0.089 $\pm$ 0.004 & 0.066 $\pm$ 0.006 & 0.116 $\pm$ 0.012 & 0.084 $\pm$ 0.006 \\
 & TS & 0.073 $\pm$ 0.008 & 0.082 $\pm$ 0.005 & 0.073 $\pm$ 0.007 & 0.111 $\pm$ 0.012 & 0.085 $\pm$ 0.006 \\
 & IR & 0.077 $\pm$ 0.008 & 0.077 $\pm$ 0.006 & 0.079 $\pm$ 0.008 & 0.116 $\pm$ 0.012 & 0.087 $\pm$ 0.006 \\
 & BCSTS & \textbf{0.012} $\pm$ 0.005 & \textbf{0.009} $\pm$ 0.004 & 0.044 $\pm$ 0.014 & 0.018 $\pm$ 0.008 & 0.021 $\pm$ 0.005 \\
 & CM-TS & 0.014 $\pm$ 0.005 & 0.022 $\pm$ 0.007 & \textbf{0.017} $\pm$ 0.008 & \textbf{0.009} $\pm$ 0.005 & \textbf{0.015} $\pm$ 0.004 \\
\addlinespace[2pt]
\quad CM-ATC & Uncal. & 0.159 $\pm$ 0.008 & 0.399 $\pm$ 0.008 & 0.469 $\pm$ 0.020 & 0.117 $\pm$ 0.016 & 0.286 $\pm$ 0.006 \\
 & TS & 0.132 $\pm$ 0.007 & 0.358 $\pm$ 0.008 & 0.434 $\pm$ 0.021 & 0.076 $\pm$ 0.015 & 0.250 $\pm$ 0.006 \\
 & IR & 0.117 $\pm$ 0.007 & 0.330 $\pm$ 0.008 & 0.400 $\pm$ 0.021 & 0.058 $\pm$ 0.014 & 0.226 $\pm$ 0.006 \\
 & BCSTS & 0.166 $\pm$ 0.007 & 0.342 $\pm$ 0.008 & 0.213 $\pm$ 0.008 & 0.112 $\pm$ 0.012 & 0.208 $\pm$ 0.004 \\
 & CM-TS & 0.122 $\pm$ 0.007 & 0.288 $\pm$ 0.008 & 0.208 $\pm$ 0.020 & 0.047 $\pm$ 0.004 & 0.166 $\pm$ 0.004 \\
\bottomrule
\end{tabular}
\end{table}

\begin{table}[pos=p]
\centering
\caption{Recall estimation error of all estimator--calibrator combinations under multi-class prevalence shift, without and with oracle prior correction. Aggregated recall is macro-averaged (balanced accuracy). Values are the MAE averaged over the 20 resampled test sets $\pm$ its bootstrap standard error (Appendix~\ref{app:stat_tests}); the last column averages the four metrics. Lowest MAE per column in bold.}
\label{tab:mitigation_mae_mc_prevalence}
\small
\setlength{\tabcolsep}{4pt}
\begin{tabular}{llccccc}
\toprule
Estimator & Calibration & Agg.\ recall & No DR & Mild DR & Ref.\ DR & Mean \\
\midrule
\multicolumn{7}{l}{\textit{Standard calibration}}\\
\quad CBPE & Uncal. & 0.034 $\pm$ 0.008 & 0.036 $\pm$ 0.003 & 0.049 $\pm$ 0.008 & 0.066 $\pm$ 0.008 & 0.046 $\pm$ 0.005 \\
 & TS & 0.077 $\pm$ 0.009 & 0.041 $\pm$ 0.003 & 0.088 $\pm$ 0.014 & 0.116 $\pm$ 0.011 & 0.080 $\pm$ 0.007 \\
 & IR & 0.093 $\pm$ 0.009 & 0.049 $\pm$ 0.005 & 0.127 $\pm$ 0.015 & 0.111 $\pm$ 0.011 & 0.095 $\pm$ 0.008 \\
 & BCSTS & \textbf{0.010} $\pm$ 0.003 & 0.072 $\pm$ 0.009 & 0.039 $\pm$ 0.008 & 0.054 $\pm$ 0.008 & 0.043 $\pm$ 0.003 \\
 & CM-TS & 0.026 $\pm$ 0.008 & 0.085 $\pm$ 0.010 & 0.085 $\pm$ 0.015 & 0.079 $\pm$ 0.011 & 0.069 $\pm$ 0.006 \\
\addlinespace[2pt]
\quad CM-DoC & Uncal. & 0.019 $\pm$ 0.007 & 0.097 $\pm$ 0.010 & 0.063 $\pm$ 0.014 & 0.090 $\pm$ 0.011 & 0.067 $\pm$ 0.005 \\
 & TS & 0.019 $\pm$ 0.007 & 0.096 $\pm$ 0.010 & 0.061 $\pm$ 0.014 & 0.091 $\pm$ 0.011 & 0.067 $\pm$ 0.006 \\
 & IR & 0.020 $\pm$ 0.007 & 0.097 $\pm$ 0.010 & 0.065 $\pm$ 0.015 & 0.092 $\pm$ 0.011 & 0.069 $\pm$ 0.006 \\
 & BCSTS & 0.020 $\pm$ 0.007 & 0.094 $\pm$ 0.010 & 0.059 $\pm$ 0.012 & 0.095 $\pm$ 0.011 & 0.067 $\pm$ 0.005 \\
 & CM-TS & 0.026 $\pm$ 0.008 & 0.085 $\pm$ 0.010 & 0.084 $\pm$ 0.015 & 0.078 $\pm$ 0.011 & 0.068 $\pm$ 0.006 \\
\addlinespace[2pt]
\quad CM-ATC & Uncal. & 0.033 $\pm$ 0.012 & 0.065 $\pm$ 0.011 & 0.094 $\pm$ 0.028 & 0.068 $\pm$ 0.015 & 0.065 $\pm$ 0.010 \\
 & TS & 0.035 $\pm$ 0.012 & 0.065 $\pm$ 0.012 & 0.105 $\pm$ 0.029 & 0.066 $\pm$ 0.015 & 0.068 $\pm$ 0.011 \\
 & IR & 0.035 $\pm$ 0.012 & 0.070 $\pm$ 0.012 & 0.108 $\pm$ 0.029 & 0.067 $\pm$ 0.015 & 0.070 $\pm$ 0.010 \\
 & BCSTS & 0.041 $\pm$ 0.012 & 0.068 $\pm$ 0.012 & 0.121 $\pm$ 0.031 & 0.068 $\pm$ 0.015 & 0.075 $\pm$ 0.011 \\
 & CM-TS & 0.042 $\pm$ 0.013 & 0.069 $\pm$ 0.012 & 0.130 $\pm$ 0.031 & 0.064 $\pm$ 0.014 & 0.076 $\pm$ 0.010 \\
\midrule
\multicolumn{7}{l}{\textit{Prior correction}}\\
\quad CBPE & Uncal. & 0.030 $\pm$ 0.007 & 0.058 $\pm$ 0.007 & 0.039 $\pm$ 0.014 & 0.075 $\pm$ 0.009 & 0.050 $\pm$ 0.004 \\
 & TS & 0.067 $\pm$ 0.008 & 0.097 $\pm$ 0.007 & 0.020 $\pm$ 0.010 & 0.121 $\pm$ 0.011 & 0.076 $\pm$ 0.005 \\
 & IR & 0.074 $\pm$ 0.008 & 0.116 $\pm$ 0.007 & 0.013 $\pm$ 0.006 & 0.106 $\pm$ 0.011 & 0.077 $\pm$ 0.005 \\
 & BCSTS & 0.011 $\pm$ 0.005 & 0.033 $\pm$ 0.007 & 0.034 $\pm$ 0.013 & 0.025 $\pm$ 0.009 & 0.026 $\pm$ 0.005 \\
 & CM-TS & 0.012 $\pm$ 0.005 & \textbf{0.012} $\pm$ 0.003 & \textbf{0.012} $\pm$ 0.006 & 0.029 $\pm$ 0.009 & \textbf{0.016} $\pm$ 0.004 \\
\addlinespace[2pt]
\quad CM-DoC & Uncal. & 0.046 $\pm$ 0.009 & 0.157 $\pm$ 0.010 & 0.083 $\pm$ 0.017 & 0.102 $\pm$ 0.011 & 0.097 $\pm$ 0.008 \\
 & TS & 0.055 $\pm$ 0.009 & 0.177 $\pm$ 0.010 & 0.085 $\pm$ 0.017 & 0.096 $\pm$ 0.011 & 0.103 $\pm$ 0.008 \\
 & IR & 0.063 $\pm$ 0.009 & 0.188 $\pm$ 0.010 & 0.086 $\pm$ 0.017 & 0.086 $\pm$ 0.011 & 0.106 $\pm$ 0.008 \\
 & BCSTS & 0.023 $\pm$ 0.006 & 0.046 $\pm$ 0.008 & 0.029 $\pm$ 0.012 & \textbf{0.010} $\pm$ 0.006 & 0.027 $\pm$ 0.006 \\
 & CM-TS & 0.012 $\pm$ 0.005 & \textbf{0.012} $\pm$ 0.003 & \textbf{0.012} $\pm$ 0.006 & 0.028 $\pm$ 0.009 & \textbf{0.016} $\pm$ 0.004 \\
\addlinespace[2pt]
\quad CM-ATC & Uncal. & 0.060 $\pm$ 0.004 & 0.180 $\pm$ 0.006 & 0.059 $\pm$ 0.016 & 0.148 $\pm$ 0.016 & 0.112 $\pm$ 0.006 \\
 & TS & 0.065 $\pm$ 0.005 & 0.170 $\pm$ 0.006 & 0.047 $\pm$ 0.015 & 0.115 $\pm$ 0.016 & 0.099 $\pm$ 0.006 \\
 & IR & 0.046 $\pm$ 0.004 & 0.100 $\pm$ 0.009 & 0.037 $\pm$ 0.013 & 0.103 $\pm$ 0.016 & 0.071 $\pm$ 0.006 \\
 & BCSTS & 0.046 $\pm$ 0.004 & 0.206 $\pm$ 0.006 & 0.067 $\pm$ 0.011 & 0.117 $\pm$ 0.011 & 0.109 $\pm$ 0.004 \\
 & CM-TS & 0.029 $\pm$ 0.003 & 0.086 $\pm$ 0.013 & 0.052 $\pm$ 0.015 & 0.027 $\pm$ 0.008 & 0.048 $\pm$ 0.005 \\
\bottomrule
\end{tabular}
\end{table}

\clearpage
\newpage

\printcredits

\section*{Declaration of generative AI and AI-assisted technologies in the manuscript preparation process}
During the preparation of this work the authors used Claude (Anthropic) and ChatGPT (OpenAI) to
improve the readability and structure of the manuscript. After using these tools, the authors
reviewed and edited the content as needed and take full responsibility for the content of the
published article.

\section*{Acknowledgements}
Calculations were performed on UBELIX (\url{https://www.id.unibe.ch/hpc}), the HPC cluster at the University of Bern. This work was supported by the Diabetes Center Berne (TF, AB, TH, LK); strategic funding of the medical faculty of the University of Bern (TH).
This research used data provided by the Stanford Center for Artificial Intelligence in Medicine and Imaging (AIMI). AIMI curated a publicly available imaging data repository containing clinical imaging and data from Stanford Health Care, Stanford Medicine Children’s Health, University HealthCare Alliance, and Packard Children's Health Alliance clinics, provisioned for research use by the Stanford Medicine Research Data Repository (STARR).

\bibliographystyle{cas-model2-names}

\bibliography{cas-refs}

\end{document}